\PassOptionsToPackage{dvipsnames}{xcolor}
\documentclass{article} %
\usepackage{iclr2027_conference,times}

\usepackage[utf8]{inputenc}
\usepackage[T1]{fontenc}
\usepackage{hyperref}
\usepackage{url}
\usepackage{booktabs}
\usepackage{multirow}
\usepackage{amsfonts}
\usepackage{amsmath,amssymb,amsthm}
\usepackage{wrapfig}
\usepackage{nicefrac}
\usepackage{microtype}
\usepackage[dvipsnames]{xcolor}
\usepackage{bbm}
\usepackage{bm}
\usepackage{graphicx}
\graphicspath{{./images/}{./}}
\usepackage{algorithm}
\usepackage{algpseudocode}
\usepackage{enumerate}
\usepackage{caption}
\usepackage{subcaption}
\usepackage{float}
\usepackage{pifont}
\usepackage[export]{adjustbox}

\newcommand{\ours}{KPop}

\newtheorem{theorem}{Theorem}
\newtheorem{proposition}{Proposition}

\newtheorem{lemma}{Lemma}

\newtheorem{definition}{Definition}

\newcommand{\E}{\mathbb{E}}
\newcommand{\1}{\mathbbm{1}}
\newcommand{\piold}{\pi_{\theta_{\mathrm{old}}}}
\newcommand{\pimu}{\mu_{\theta_{\mathrm{old}}}}
\newcommand{\pitheta}{\pi_\theta}
\newcommand{\KL}[2]{D_{\mathrm{KL}}\!\left(#1\,\|\,#2\right)}
\newcommand{\KLB}[2]{D_{\mathrm{KL}}^{B}\!\left(#1\,\|\,#2\right)}

\title{Bounding Token Divergence to Unlock Stable\\ Reinforcement Learning for Large Language Models}

\author{Yan Sun$^{1,2*}$ \quad Jia Guo$^{1*}$ \quad Zhenyu Huang$^{1}$ \quad Zihao Wang$^{1}$ \quad Zujie Wen$^{1}$ \\
\textbf{Zhiqiang Zhang$^{1}$ \quad Jun Zhou$^{1}$ \quad Stanley Kok$^{2}$} \\
$^{1}$Ant Group \quad $^{2}$National University of Singapore \\
$^{*}$Equal contribution. Yan Sun's work was done during an internship at Ant Group.}

\iclrfinalcopy
\begin{document}

\maketitle

\begin{abstract}
Decoupled reinforcement learning from verifiable rewards (RLVR) relies on separate inference and training engines that, despite sharing identical weights, assign different token-level probabilities due to floating-point non-determinism and stochastic expert routing. The resulting importance-sampling corruption destabilizes policy-gradient training, particularly for Mixture-of-Experts (MoE) models. We first examine \textit{IcePop}, a token-level ratio mask that eliminates extreme discrepancies between inference and training probabilities and restores training stability. Analysis reveals, however, that any constant ratio threshold over-masks low-probability tokens because the softmax partition function attenuates perturbations for frequent tokens while leaving rare tokens disproportionately vulnerable to them. We then propose \textit{\ours}, which replaces the fixed ratio window with a symmetric binary KL divergence criterion. The binary KL naturally widens its tolerance at low token probability and tightens it at high probability, matching the heteroscedastic noise structure. The symmetric formulation further eliminates directional leakage inherent in one-sided constraints. Experiments on dense and MoE architectures across mathematical reasoning benchmarks show that \ours{} retains significantly more rare-token gradient signal than existing methods while improving both training stability and final evaluation accuracy.
\end{abstract}

\begin{figure}[h]
  \centering
  \includegraphics[width=\linewidth]{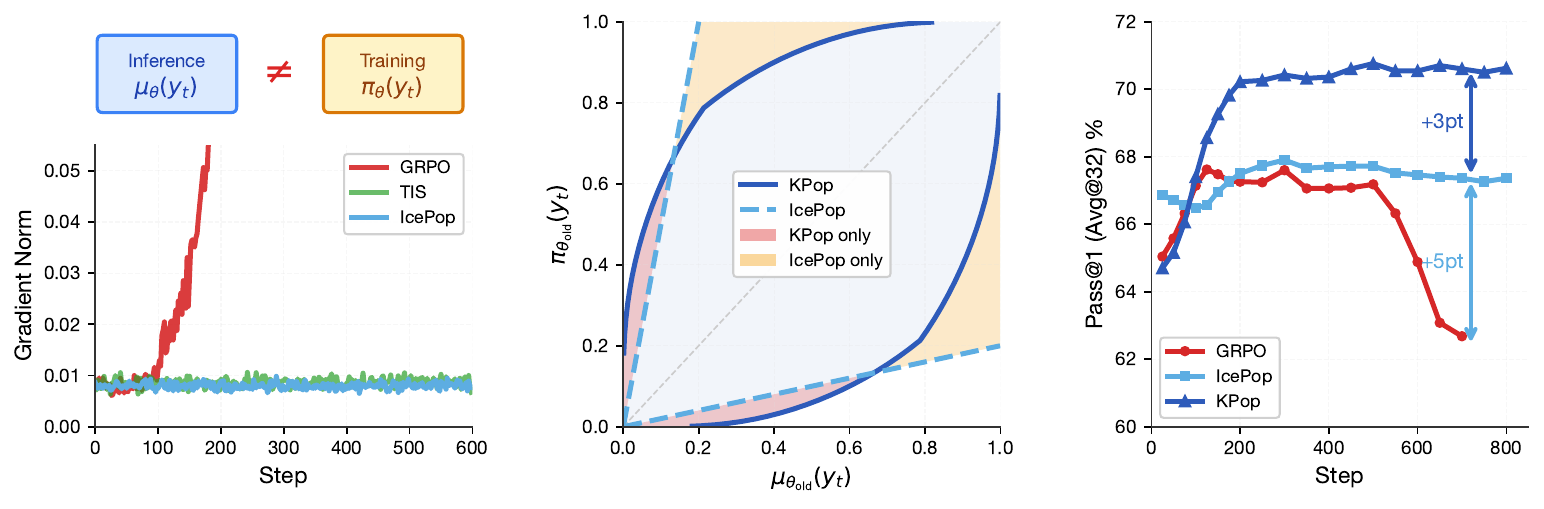}
  \caption{Overview. \textbf{(Left)}~In decoupled RLVR, a separate inference engine ($\mu_\theta$) generates rollouts and a training engine ($\pi_\theta$) computes gradients. Despite sharing identical weights, the two engines assign different token probabilities due to floating-point non-determinism and MoE routing differences. Vanilla GRPO's gradient norm explodes; IcePop and TIS remain stable. \textbf{(Middle)}~Acceptance regions in the $(\pimu(y_t), \piold(y_t))$ plane. IcePop's constant-ratio boundary (dashed) over-masks \textcolor{Maroon!80}{low-probability tokens}; \ours's binary KL boundary (solid) is more permissive for rare tokens and stricter for \textcolor{Apricot}{common tokens}. \textbf{(Right)}~AIME 2025 accuracy on Ring-mini (MoE). \ours{} improves over IcePop by ${\sim}3$ points, and IcePop improves over vanilla GRPO by ${\sim}5$ points as GRPO collapses.}
  \label{fig:main}
\end{figure}

\section{Introduction}
\label{sec:intro}
Reinforcement learning with verifiable rewards (RLVR) has become a standard
approach for training large language models on reasoning
tasks~\citep{shao2024deepseekmath,guo2025deepseek}.
To scale RLVR to large models,
practitioners employ decoupled architectures in which a high-throughput
inference engine (e.g., SGLang~\citep{zheng2024sglang}) generates rollouts
and a separate training engine (e.g., Megatron-LM~\citep{shoeybi2019megatron})
computes gradients and updates weights.
Even when both engines load identical model weights, they assign different
token-level log-probabilities due to floating-point non-determinism (different reduction orders in parallel summations, fused kernel implementations)
and non-deterministic routing in Mixture-of-Experts (MoE) models.
We refer to the per-token discrepancy $|\log \piold(y_t) - \log \pimu(y_t)|$ as \emph{token divergence}. When token divergence is large, the
importance-sampling (IS) weights that every policy-gradient algorithm relies
on become corrupted, leading to severe training instability. Existing corrections such as TIS~\citep{miniRL2025}, which caps the per-token ratio $\piold(y_t)/\pimu(y_t)$, mitigate but do not eliminate this problem.

A straightforward mitigation is to mask tokens whose probability ratio
between the two engines deviates beyond a fixed window. This approach,
\textbf{IcePop}~\citep{zhao2025icepop}, stabilizes large-scale MoE
training in practice, as we confirm (Figure~\ref{fig:main}). However,
IcePop disproportionately prunes low-probability tokens, which carry
much of the gradient signal for
exploration~\citep{yu2025dapo,liu2025rlcollapse}.
We show that this over-masking is not a tuning artifact but a structural
consequence of softmax normalization. The partition function absorbs
perturbations for high-probability tokens while leaving low-probability
tokens vulnerable to them, producing heteroscedastic noise that a constant threshold
cannot accommodate.

To address this miscalibration, we propose \textbf{\ours}
(\underline{K}L-\underline{Pop}), a framework that replaces the constant ratio
threshold with a symmetric binary KL divergence criterion. The binary KL
on the two-event space $\{y_t, \neg y_t\}$, where $y_t$ denotes the actually generated token and $\neg y_t$ aggregates all other vocabulary entries, provides probability-adaptive
tolerance that widens for rare tokens and tightens for common ones,
matching the noise structure without over-masking. The symmetric
formulation further eliminates directional leakage that arises from
one-sided constraints. Empirically, \ours{} retains more rare-token gradient signal than IcePop and achieves higher evaluation accuracy on both dense
and MoE architectures.
We summarize our main contributions below.
\begin{enumerate}[(1)]
  \item We deploy IcePop, a token-level ratio mask that stabilizes MoE
    training in practice, and identify through theoretical analysis that its
    constant cutoff inherently miscalibrates against the heteroscedastic
    noise induced by softmax normalization.
  \item We introduce a binary KL criterion between the training and inference engines that naturally adapts to
    token probability, providing a principled replacement for
    ratio thresholds.
  \item We present \ours{} rigorously proving that its symmetric binary KL formulation controls bidirectional system noise. \ours{} is compatible with existing IS correction methods and improves stability across dense and MoE architectures.\footnote{Code will be released upon acceptance pending approval.}
\end{enumerate}

\section{Preliminaries}
\label{sec:setup}

\subsection{RLVR Objective}
Given a prompt $x$ and a group of sampled responses
$\{y^{(i)}\}_{i=1}^{G}$, GRPO~\citep{shao2024deepseekmath} optimizes the
clipped policy-gradient objective
\begin{equation}
  \mathcal{J}(\theta) = \E_{x,\, \{y^{(i)}\}_{i=1}^G}\!\left[
    \frac{1}{G} \sum_{i=1}^G \left(
      \min\!\left( r_i(\theta)\hat{A}_i,\;
        \operatorname{clip}\!\left(r_i(\theta),\,
          1{-}\epsilon_{-},\, 1{+}\epsilon_{+}\right)\hat{A}_i
      \right)
      - \beta\, \mathbb{D}_{\text{KL}}(
        \pitheta \| \pi_{\text{ref}})
    \right)
  \right],
  \label{eq:grpo_obj}
\end{equation}
where $r_i(\theta) = \pitheta(y^{(i)}|x)/\piold(y^{(i)}|x)$ is the importance-sampling ratio, $\hat{A}_i = (R(x,y^{(i)}) - \bar{R})/\sigma_R$ is the group-relative advantage with reward $R$, group mean $\bar{R}$, and standard deviation $\sigma_R$, $\epsilon_{\pm}$ are the clipping bounds, and $\beta$ weights a KL penalty toward a reference policy $\pi_{\text{ref}}$. In a single-engine system, the rollout policy and the training policy share the same forward pass, so $\piold$ is simply the policy snapshot at rollout time.

\subsection{Two-Engine Architecture and the Mismatch Problem}
\label{sec:two_engine}
In large-scale RLVR, an inference engine
(e.g., SGLang) generates rollouts and records
per-token log-probabilities, while a training
engine (e.g., Megatron-LM) loads the same weights $\theta_{\mathrm{old}}$, recomputes a forward pass, and performs the gradient update. We write $\pimu$ and $\piold$ for the distributions computed by the inference and training engines at the same parameters $\theta_{\mathrm{old}}$. The shared subscript is deliberate: the parameters are identical, but the two engines are different numerical programs (different kernels, precision, parallel layouts, and, for MoE, possibly different expert selections, \S\ref{sec:moe_routing}), so for the same prefix they produce slightly different logits and hence $\piold(y_t) \neq \pimu(y_t)$. For each generated token $y_t$ we use the shorthand
\begin{equation}
  q_t = \pimu(y_t), \qquad p_t = \piold(y_t), \qquad u_t = \pitheta(y_t),
  \label{eq:notation}
\end{equation}
namely the rollout probability, the training-engine probability before the update, and the training-engine probability during the update. We define the \emph{token divergence} as $|\log p_t - \log q_t|$.

In a single-engine system $p_t = q_t$ by construction; in a decoupled system this equality breaks. Since the tokens were sampled from $\pimu$, the correct IS denominator in Eq.~\eqref{eq:grpo_obj} is $q_t$, and using $p_t$ instead introduces an uncontrolled error into every gradient step. The question this paper addresses is how to decide, for each token, whether to trust its gradient given $p_t$ and $q_t$. The challenge is that the acceptable deviation is not constant across probability levels.

\subsection{MoE Routing Instability}
\label{sec:moe_routing}

For dense models, the mismatch between $p_t$ and $q_t$ is mild, arising only from kernel-level
floating-point differences such as non-deterministic reduction order and fused operations. For
MoE models, the dominant source of mismatch
is \emph{non-deterministic top-$K$ routing}~\citep{fedus2022switch,jiang2024mixtral}. The router computes gating
scores $g_k = \mathrm{softmax}(\mathbf{W}_r \mathbf{h}_t)_k$ and selects
the top-$K$ experts. Small hidden-state differences between engines can change the selected subset when expert scores are nearly tied, and a different expert set shifts the entire logit vector. Expert parallelism and low precision~\citep{yan2025megatronmoe} amplify this, producing extreme deviations between $p_t$ and $q_t$.

\section{IcePop: Stabilization via Ratio Masking}
\label{sec:icepop}

\subsection{Filtering Extreme Discrepancy Ratios}
\label{sec:icepop_method}
In MoE models the ratio $p_t/q_t$ can deviate substantially from one because of
routing instability. Most tokens satisfy
$p_t/q_t \approx 1$, but a heavy tail extends beyond $5$ or below $0.2$. These outliers
contribute disproportionately to gradient variance, compound across long reasoning sequences, and frequently trigger training collapse (Figure~\ref{fig:main}). A natural first response is to hard-mask tokens whose discrepancy ratio leaves a predefined window.

\begin{definition}[IcePop~\citep{zhao2025icepop}]
\label{def:icepop}
IcePop applies the token-level mask
$\mathcal{M}_{\mathrm{IcePop}}(t) = \1\!\left[p_t/q_t \in [\alpha,\,\beta]\right]$,
with bounds $[\alpha,\beta]$ chosen empirically to remove the heavy tail of the ratio distribution while retaining most tokens. The masked policy loss is
\begin{equation}
  \ell_t^{\mathrm{IcePop}}
    = \frac{p_t}{q_t} \cdot \mathcal{M}_{\mathrm{IcePop}}(t) \cdot
      \min\!\bigl(
        A_t\,\tfrac{u_t}{p_t},\;
        A_t\,\operatorname{clip}\!\bigl(\tfrac{u_t}{p_t},\,1{-}\epsilon_{-},\,1{+}\epsilon_{+}\bigr)
      \bigr),
  \label{eq:icepop_loss}
\end{equation}
where $A_t = \hat{A}_i$ is the sequence-level advantage applied to every token of response $i$.
\end{definition}

Here $p_t/q_t$ corrects the importance sampling from $\pimu$ to $\piold$, the mask removes corrupted tokens, and the clipped term controls the policy-drift ratio $u_t/p_t$ exactly as in Eq.~\eqref{eq:grpo_obj}. This thresholding stabilizes training where vanilla GRPO collapses (Figure~\ref{fig:main}, right; Appendix Figure~\ref{fig:icepop_preliminary}).

\begin{figure}[t]
  \centering
  \begin{minipage}{0.4\textwidth}
    \includegraphics[width=\linewidth]{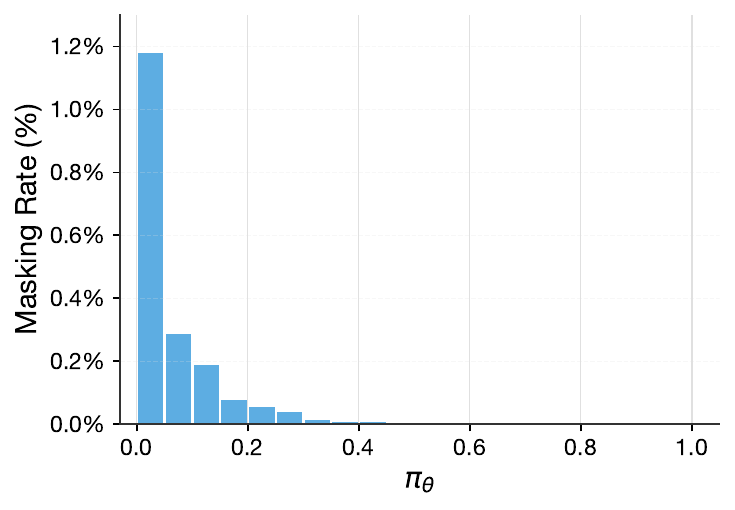}
  \end{minipage}\hfill
  \begin{minipage}{0.56\textwidth}
    \caption{IcePop masking rate by $\piold$ probability bin. Tokens with $\piold(y_t) < 0.05$ are masked at about $1.2\%$, whereas tokens with $\piold(y_t) > 0.4$ are almost never masked.}
    \label{fig:icepop_masking}
  \end{minipage}
\end{figure}

\subsection{The Over-Masking Problem}
\label{sec:icepop_observation}

Figure~\ref{fig:icepop_masking} shows that tokens in the lowest probability
bin are masked at roughly $1.2\%$, whereas tokens with $p_t > 0.4$ are
virtually never masked. Low-probability tokens carry the gradient signal that moves the policy toward new high-reward trajectories~\citep{yu2025dapo,liu2025rlcollapse}, so this asymmetric pruning limits reward improvement. The next section shows that any fixed threshold on $p_t/q_t$ removes rare tokens more aggressively, and that a useful masking rule must vary its acceptance width with token probability.

\section{Analysis of Token Divergence}
\label{sec:theory}

This section explains why IcePop over-masks rare tokens by analyzing how engine differences propagate through softmax normalization.

\subsection{Softmax Absorption}
\label{sec:softmax_absorption}

Both engines compute logits $\mathbf{z} = W_{\mathrm{LM}}\,\mathbf{h} \in \mathbb{R}^V$ from a hidden state $\mathbf{h}$ and apply softmax. Because of the numerical differences in \S\ref{sec:moe_routing}, the hidden states differ between engines. Let $\mathbf{z}$ and $\mathbf{z} + \boldsymbol{\xi}$ be the training- and inference-engine logits, where $\boldsymbol{\xi} = W_{\mathrm{LM}}\,\Delta\mathbf{h}$ is the logit perturbation induced by the hidden-state difference $\Delta\mathbf{h}$, and write $p_j = \mathrm{softmax}(\mathbf{z})_j$ and $q_j = \mathrm{softmax}(\mathbf{z} + \boldsymbol{\xi})_j$. For the generated token $y = y_t$, the log-ratio satisfies the exact identity
\begin{equation}
  \log\frac{p_{y}}{q_{y}}
  \;=\;
  -\xi_{y} + \log\sum\nolimits_j p_j e^{\xi_j}
  \;\approx\;
  -\xi_{y} + \bar\xi,
  \qquad
  \bar\xi := \textstyle\sum_{j} p_j \xi_j,
  \label{eq:eps_eff}
\end{equation}
where the approximation linearizes the log-partition around $\boldsymbol{\xi} = \mathbf{0}$ (higher-order terms are given in Appendix~\ref{app:higher_order}). When $p_y$ is large, the token's own perturbation contributes heavily to the mean $\bar\xi$ and the two terms largely cancel. When $p_y$ is small, it contributes almost nothing to $\bar\xi$ and the perturbation survives. Softmax normalization therefore attenuates discrepancy for frequent tokens much more than for rare ones.

\begin{lemma}[Heteroscedastic token divergence]
\label{lem:hetero_noise}
Assume i.i.d.\ perturbations $\xi_j$ with mean zero and variance $\sigma^2$. For a token $y$ with training-engine probability $p = p_y$, to first order,
\begin{equation}
  \mathrm{Var}\!\left[\log\tfrac{p_y}{q_y} \,\middle|\, \mathbf{p}\right]
  =
  \sigma^2\,\bigl\|\mathbf{e}_y - \mathbf{p}\bigr\|^2
  =
  \sigma^2\bigl[(1-p)^2 + \mathcal R\bigr],
  \qquad
  \mathcal R = \textstyle\sum_{j\neq y} p_j^2,
  \label{eq:var_exact_final}
\end{equation}
where $\mathbf{e}_y$ is the indicator vector of $y$. When $\mathcal R \ll (1-p)^2$,
$\mathrm{Std}[\log(p_y/q_y) \mid \mathbf{p}] \approx \sigma(1-p)$.
\end{lemma}

The proof is in Appendix~\ref{app:proof_hetero}. Note that $\mathbf{e}_y - \mathbf{p} = \nabla_{\mathbf{z}} \log p_y$ is exactly the logit gradient of the token's log-likelihood. The engine noise on a token's log-ratio is therefore proportional to the size of that token's own policy gradient. A constant threshold on $|\log(p_t/q_t)|$ rejects rare tokens far more often than common ones, not because they are more corrupted, but because their noise floor is structurally higher, and it does so in proportion to how much each token could change the policy. This is the over-masking in Figure~\ref{fig:icepop_masking}.

\textbf{Empirical verification.} The i.i.d.\ assumption is a tractable approximation, since $\boldsymbol{\xi} = W_{\mathrm{LM}}\,\Delta\mathbf{h}$ is correlated across the vocabulary. The predicted $(1-p)$ scaling nevertheless holds for synthetic noise ($R^2 \in [0.71, 0.97]$), LM-head perturbations of real dense and MoE models ($R^2{=}0.79$, $0.93$), and deeper perturbations for MoE tokens with unchanged routing ($R^2{=}0.89$); routing-flipped tokens show a higher, probability-independent noise floor (Appendix~\ref{app:verification_detail}). The mask introduced next evaluates exact divergences and does not rely on the approximation.

\subsection{Design Requirements}
\label{sec:diagnosis}

The analysis yields two requirements: (1) the tolerance must be probability-adaptive, since discrepancy noise scales as $\sigma(1{-}p)$; and (2) the criterion must use only $p_t$ and $q_t$, since the full perturbation $\boldsymbol{\xi}$ is unobservable and the inference engine records only sampled-token probabilities.

\section{\ours: Symmetric Binary KL Masking}
\label{sec:kpop}

\ours{} satisfies both requirements of \S\ref{sec:diagnosis} using binary KL divergence. We define the mask (\S\ref{sec:full_kpop}), show why it gives probability-adaptive tolerance (\S\ref{sec:kl_mask}), justify symmetry (\S\ref{sec:sym}), explain why retaining rare tokens is beneficial (\S\ref{sec:rare}), and separate \ours{} from update trust regions such as DPPO (\S\ref{sec:dppo}).

\subsection{Algorithm}
\label{sec:full_kpop}

\begin{definition}[\ours]
\label{def:kpop}
Given a tolerance $\delta > 0$, the \ours{} mask is
\begin{equation}
  \mathcal{M}_{\mathrm{\ours}}(t)
  =
  \1\!\bigl[\KLB{p_t}{q_t} \le \delta\bigr]
  \cdot
  \1\!\bigl[\KLB{q_t}{p_t} \le \delta\bigr],
  \label{eq:kpop_mask}
\end{equation}
where $\KLB{p}{q} = p\log\tfrac{p}{q} + (1{-}p)\log\tfrac{1{-}p}{1{-}q}$ is the binary KL divergence between the Bernoulli distributions $(p_t, 1-p_t)$ and $(q_t, 1-q_t)$ on the two-event space $\{y_t, \neg y_t\}$.
\end{definition}

The token loss follows IcePop (Eq.~\ref{eq:icepop_loss}) with $\mathcal{M}_{\mathrm{\ours}}$ in place of the constant ratio window:
\begin{equation}
  \ell_t
  =
  \frac{p_t}{q_t} \cdot \mathcal{M}_{\mathrm{\ours}}(t) \cdot
  \min\!\bigl(
    A_t\,\tfrac{u_t}{p_t},\;
    A_t\,\operatorname{clip}\!\bigl(\tfrac{u_t}{p_t},\,1{-}\epsilon_{-},\,1{+}\epsilon_{+}\bigr)
  \bigr).
  \label{eq:kpop_loss}
\end{equation}

\textbf{Cost.} The mask needs only $p_t$ and $q_t$, which the training and inference engines already produce as per-token log-probabilities. It is a handful of element-wise operations on tensors that are already materialized: $O(1)$ time and memory per token, no extra forward pass, and no vocabulary-wide logits.
Pseudocode is in Appendix~\ref{app:algorithm}.

\subsection{Probability-Adaptive Acceptance via Binary KL}
\label{sec:kl_mask}

\begin{proposition}[Local log-ratio form of the binary KL bound]
\label{prop:kl_logit_local}
Let $\ell = \log(p_t/q_t)$ and $p = p_t$. For $|\ell| \ll 1$,
$\KLB{p}{q} = \frac{p}{2(1{-}p)}\,\ell^2 + O(|\ell|^3)$, so $\KLB{p}{q} \leq \delta$ implies, up to higher-order terms,
\begin{equation}
  |\log(p_t/q_t)|
  \;\lesssim\;
  \sqrt{2\delta\,(1{-}p)/p}.
  \label{eq:kl_logit_bound}
\end{equation}
\end{proposition}

The proof is a Taylor expansion (Appendix~\ref{app:proof_prop1}). The tolerated log-ratio deviation grows as $p$ decreases, which is the probability-adaptive behavior required by Lemma~\ref{lem:hetero_noise}: a single $\delta$ gives wider tolerance where noise is large (low $p$) and tighter tolerance where it is small (high $p$). The tolerance $\sqrt{2\delta(1{-}p)/p}$ grows faster than the noise scale $\sigma(1{-}p)$, so binary KL is a sufficient acceptance condition that is uniformly more permissive for rare tokens rather than an exact noise-matching test. This margin removes the over-masking of \S\ref{sec:icepop_observation}, and $\delta$ sets the width of the acceptance region at every probability level at once.

\subsection{Symmetric Formulation for Bidirectional Discrepancy}
\label{sec:sym}

\begin{figure}[t]
  \centering
  \begin{minipage}{0.52\textwidth}
    \includegraphics[width=\linewidth]{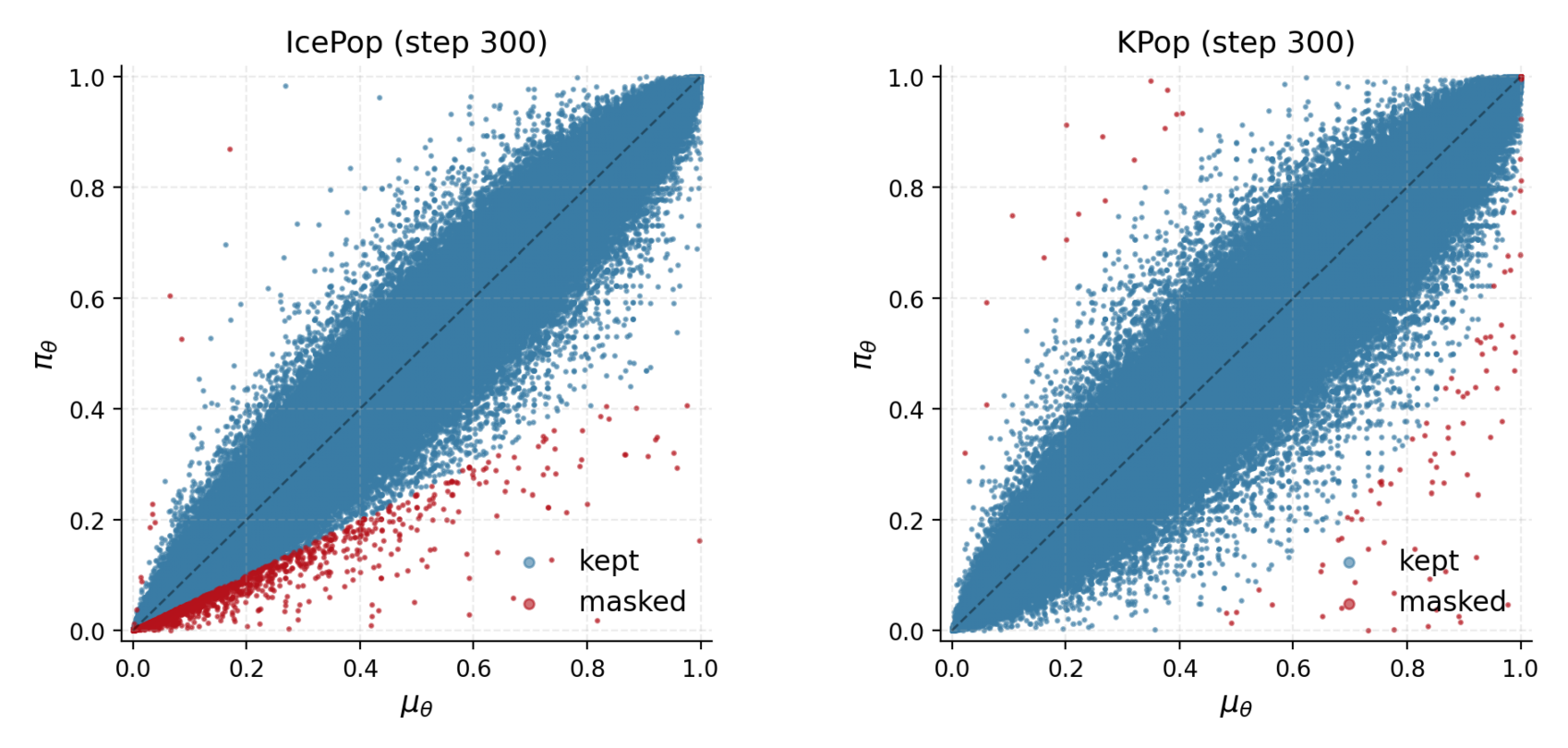}
  \end{minipage}\hfill
  \begin{minipage}{0.45\textwidth}
    \caption{Token masking on Ring-mini. \textbf{(Left)}~IcePop concentrates masked tokens (\textcolor{Maroon}{red}) in the low-probability region. \textbf{(Right)}~\ours{} spreads masked tokens along the acceptance boundary, filtering corrupted tokens at every probability level.}
    \label{fig:pq_scatter}
  \end{minipage}
\end{figure}

Token pairs $(p_t, q_t)$ concentrate in a band around the diagonal with deviations in both directions (Figure~\ref{fig:pq_scatter}), so the acceptance region should be centered on the diagonal. A one-sided binary KL constraint is not, because $\KLB{p}{q}$ and $\KLB{q}{p}$ differ:

\begin{proposition}[Directional leakage of one-sided binary KL]
\label{prop:asym_leak}
For $q = p + \Delta$,
$\KLB{q}{p} - \KLB{p}{q} = \frac{(1-2p)\,\Delta^3}{6p^2(1-p)^2} + O(\Delta^4)$.
Hence for $p < \tfrac{1}{2}$ and $q > p$ there exist pairs with
$\KLB{p}{q} \leq \delta < \KLB{q}{p}$, which a one-sided rule admits and a symmetric rule rejects.
\end{proposition}

\begin{theorem}[Two-sided control under symmetric binary KL]
\label{thm:sym_kl_twoside}
If $\KLB{p}{q} \leq \delta$ and $\KLB{q}{p} \leq \delta$, then under the quadratic approximation
$|p - q| \leq \sqrt{2\delta \cdot \min\bigl(p(1{-}p),\, q(1{-}q)\bigr)}$.
\end{theorem}

Proofs are in Appendix~\ref{app:proofs}. A forward-only mask lets through tokens where the inference engine assigns much higher probability than the training engine; these carry extreme IS ratios and noisy gradients. \ours{} accepts only the intersection of the two one-sided regions, a band whose width scales as $\sqrt{p(1-p)}$ around the diagonal. The quadratic approximation is used only for interpretation; the mask evaluates exact binary KL, and the exact and approximate boundaries nearly coincide for $\delta \le 0.75$ (Appendix~\ref{app:quadratic_accuracy}). Since the two directions differ only at third order in $\Delta$, symmetric and one-sided masks agree on most small-discrepancy tokens and differ on the large-discrepancy tail, which is where MoE routing flips live (\S\ref{sec:ablation}).

\subsection{Why Retaining Rare Tokens Helps}
\label{sec:rare}

Rare tokens have large gradients, so one might expect that masking them aggressively, as IcePop does, is what stabilizes training. Our analysis says otherwise, for three reasons.

\emph{Gradient size and unreliability are different quantities.} By Lemma~\ref{lem:hetero_noise}, the engine noise on $\log(p_t/q_t)$ has scale $\sigma\|\nabla_{\mathbf{z}}\log p_{y_t}\|$. A large ratio on a rare token is therefore what a small, benign perturbation produces, not evidence of corruption. A constant ratio threshold is effectively a threshold on the gradient norm: it preferentially deletes the tokens whose gradients $\mathbf{e}_{y}-\mathbf{p}$ point toward currently unlikely continuations, which is the exploration signal RLVR needs~\citep{yu2025dapo}.

\emph{What \ours{} keeps is still bounded.} Every retained token satisfies $|p_t-q_t| \le \sqrt{2\delta\,\min(p_t(1{-}p_t), q_t(1{-}q_t))}$ (Theorem~\ref{thm:sym_kl_twoside}): the two engines agree on the probability mass of the event within a margin that shrinks with $p_t$. Tokens whose mismatch is large relative to their probability scale, including routing-flip outliers, are still rejected at every probability level (Figure~\ref{fig:pq_scatter}).

\emph{Magnitude is controlled elsewhere.} A rare token enters a batch only with frequency $q_t$, and its update passes through the same drift clip on $u_t/p_t$ as every other token. Empirically, retaining these tokens does not cause gradient spikes: the gradient norm of symmetric \ours{} stays flat throughout training (Appendix Figure~\ref{fig:ablation}(b); Appendix Figure~\ref{fig:dense_more_baselines_eval}), while \ours{} keeps about twice as many exactly matching tokens and improves AIME 2025 accuracy over IcePop on Ring-mini (\S\ref{sec:exp_moe}).

\subsection{Relation to Update Trust Regions (DPPO)}
\label{sec:dppo}

DPPO~\citep{qi2025dppo} also uses a binary KL, but as a trust region on the \emph{policy update}. With $d_t = \KLB{p_t}{u_t}$, it keeps a token's gradient according to the advantage sign,
\begin{equation}
  m_t^{\mathrm{DPPO}} =
  \begin{cases}
    \1\{d_t\le\kappa_+ \lor u_t\le p_t\}, & A_t>0,\\
    \1\{d_t\le\kappa_- \lor u_t\ge p_t\}, & A_t<0,
  \end{cases}
  \;\;
  g_t^{\mathrm{DPPO}} = m_t^{\mathrm{DPPO}}\,\mathrm{sg}\!\left[\min\!\left(\tfrac{u_t}{p_t},c\right)\right] A_t\nabla_\theta\log u_t,
  \label{eq:dppo}
\end{equation}
i.e.\ it blocks updates that have already moved far from $\piold$ in the advantage-improving direction ($\mathrm{sg}$ is stop-gradient and $c$ a ratio cap).

\begin{proposition}[DPPO is blind to engine mismatch]
\label{prop:dppo_blind}
$m_t^{\mathrm{DPPO}}$ and $g_t^{\mathrm{DPPO}}$ depend on $(p_t,u_t,A_t)$ only. In particular, at the first update on each rollout batch ($u_t=p_t$, so $d_t=0$), every token passes, whatever $q_t$ is.
\end{proposition}

DPPO could instead be anchored at the inference engine, replacing $p_t$ by $q_t$ in Eq.~\eqref{eq:dppo}, so that its divergence sees the mismatch. This does not recover a mismatch filter:

\begin{proposition}[Rollout-anchored DPPO leaks by advantage sign]
\label{prop:dppo_anchor}
With anchor $q_t$, at $u_t=p_t$ the DPPO gate becomes
$\1\{\KLB{q_t}{p_t}\le\kappa_\pm\} \vee \1\{\mathrm{sign}(A_t)\,(p_t-q_t)\le 0\}$.
Every token with $p_t\le q_t$ passes when $A_t>0$, and every token with $p_t\ge q_t$ passes when $A_t<0$, however large the mismatch. In the second case the token receives weight $\min(p_t/q_t, c)$, which can reach $c$.
\end{proposition}

Both statements follow directly from Eq.~\eqref{eq:dppo}. Anchoring DPPO at $q_t$ also makes it spend its trust-region budget on engine noise rather than on policy drift. \ours{} tests both directions independently of $A_t$, so it rejects the tokens that Propositions~\ref{prop:dppo_blind} and~\ref{prop:dppo_anchor} admit. Conversely, \ours{} does not limit policy drift. The two controls are complementary and compose into a single estimator,
\begin{equation}
  g_t^{\mathrm{comb}} = \mathcal{M}_{\mathrm{\ours}}(t)\, m_t^{\mathrm{DPPO}}\,
  \mathrm{sg}\!\left[\tfrac{p_t}{q_t}\min\!\left(\tfrac{u_t}{p_t},c\right)\right] A_t\,\nabla_\theta\log u_t,
  \label{eq:comb}
\end{equation}
which keeps DPPO's drift control while removing the mismatched tokens it cannot see. Appendix Table~\ref{tab:dppo_concept} summarizes the distinction.

\section{Experiments}
\label{sec:experiments}

We study a dense model where mismatch is mild (\S\ref{sec:exp_dense}) and MoE models where routing discrepancy is severe (\S\ref{sec:exp_moe}), and ablate symmetry and $\delta$ (\S\ref{sec:ablation}).

\subsection{Setup}
\label{sec:setup_exp}

\textbf{Models and data.}
We use the dense Qwen3-4B-Instruct-2507~\citep{qwen3}, a low-discrepancy control, and two public MoE models with top-$K$ routing: Ring-mini-2.0 and Ring-flash-2.0 (100B total, 6.1B active parameters).\footnote{\url{https://huggingface.co/inclusionAI/Ring-mini-2.0}, \url{https://huggingface.co/inclusionAI/Ring-flash-2.0}} Qwen3-4B and Ring-mini are trained on DAPO-Math~\citep{yu2025dapo} with binary reward. Ring-flash is trained on a mixture of mathematics, code, logic, and STEM RLVR data.

\textbf{Evaluation.}
We report Pass@1 averaged over 32 samples (Avg@32) on AIME 2024, AIME 2025, and HMMT 2025 every 25 steps. For Ring-flash we also report LiveCodeBench v6 (code generation) and ARC-AGI-2 (abstract reasoning).\footnote{\url{https://livecodebench.github.io}, \url{https://arcprize.org/arc-agi/2}} Tables report the best checkpoint.

\textbf{Methods.}
All methods build on GRPO (Eq.~\ref{eq:grpo_obj}); on the dense model we additionally compare with DPPO (\S\ref{sec:exp_dense}). Baselines: TIS (truncated per-token IS) and Seq-TIS (sequence-level)~\citep{miniRL2025} with cap $C{=}3$; Seq-MIS (sequence-level masked IS) and Geo-MIS (geometric-mean MIS)~\citep{li2025trm}; and IcePop ($\alpha{=}0.5$, $\beta{=}5.0$). \ours{} selects $\delta$ from $\{0.1, 0.5, 0.75, 2.0\}$ (\S\ref{sec:ablation}).

\textbf{Infrastructure.}
SGLang~\citep{zheng2024sglang} for inference and Megatron-LM~\citep{shoeybi2019megatron} for training on 32 H200 GPUs. Learning rate $10^{-6}$, 8 responses per prompt, batch size 16, asymmetric clipping $\epsilon_+{=}0.28$~\citep{yu2025dapo}. All methods share the training seed (42).

\subsection{Dense Model}
\label{sec:exp_dense}

On Qwen3-4B-Instruct, $p_t \approx q_t$ for most tokens. Among mismatch corrections, \ours{} ($\delta{=}0.75$) achieves the best accuracy on all three benchmarks (Appendix Figure~\ref{fig:dense_eval}). Because the discrepancy mask rarely fires here, the gain comes from not filtering exploratory low-probability tokens unnecessarily. TIS, Seq-TIS, Seq-MIS, and IcePop track vanilla GRPO closely, since their corrections have little effect when the ratio is near one (TIS later collapses after step 1500, Appendix~\ref{app:dense_additional}); Geo-MIS collapses around step 800, indicating that its geometric-mean threshold is too aggressive even when per-token discrepancy is small.

\textbf{Comparison with DPPO.} We also train DPPO~\citep{qi2025dppo} in this setup with the same data and budget, using the official binary-KL implementation and defaults ($\kappa_\pm{=}0.05$, ratio cap $c{=}10^4$). DPPO reaches higher best-checkpoint accuracy than \ours{}: 70.2/61.4/38.3 vs.\ 64.0/58.0/27.0 on AIME24/AIME25/HMMT25. On this model the comparison mainly changes the \emph{update rule}, not the mismatch filter: \ours{} keeps GRPO's PPO ratio clip and changes only which tokens enter it, whereas DPPO replaces that clip with a binary-KL trust region on policy drift, the component it was designed to improve. Conversely, DPPO applies no inference--training correction (Proposition~\ref{prop:dppo_blind}), which is the component \ours{} provides and which matters when the engines disagree (\S\ref{sec:exp_moe}). The two act on different terms and compose (Eq.~\ref{eq:comb}): with small mismatch, DPPO's update rule is the stronger choice, and the \ours{} mask adds to it at $O(1)$ cost.

\subsection{MoE Models}
\label{sec:exp_moe}

\begin{figure}[t]
  \centering
  \includegraphics[width=0.245\textwidth]{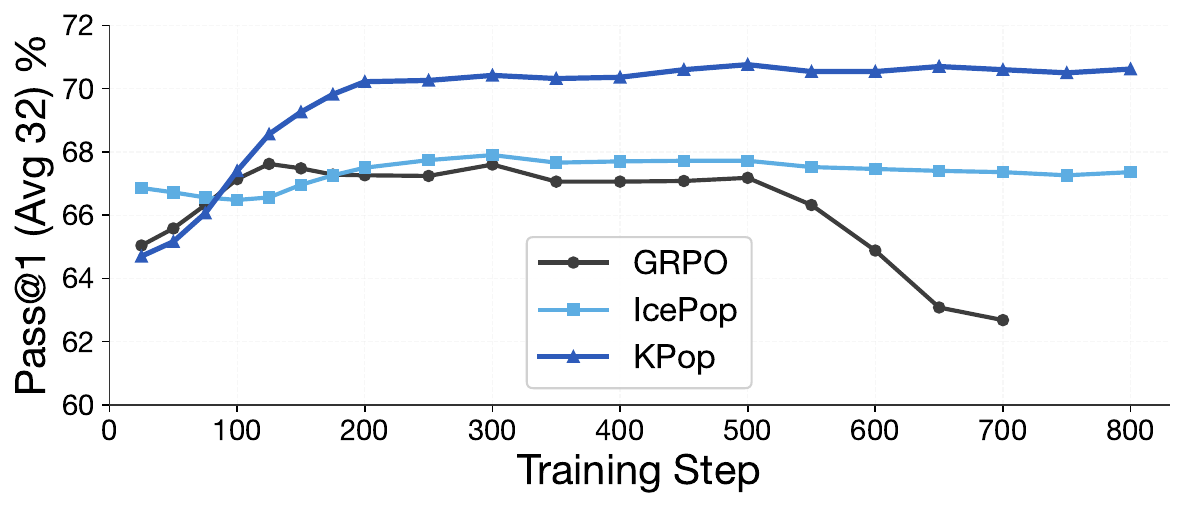}\hfill
  \includegraphics[width=0.245\textwidth]{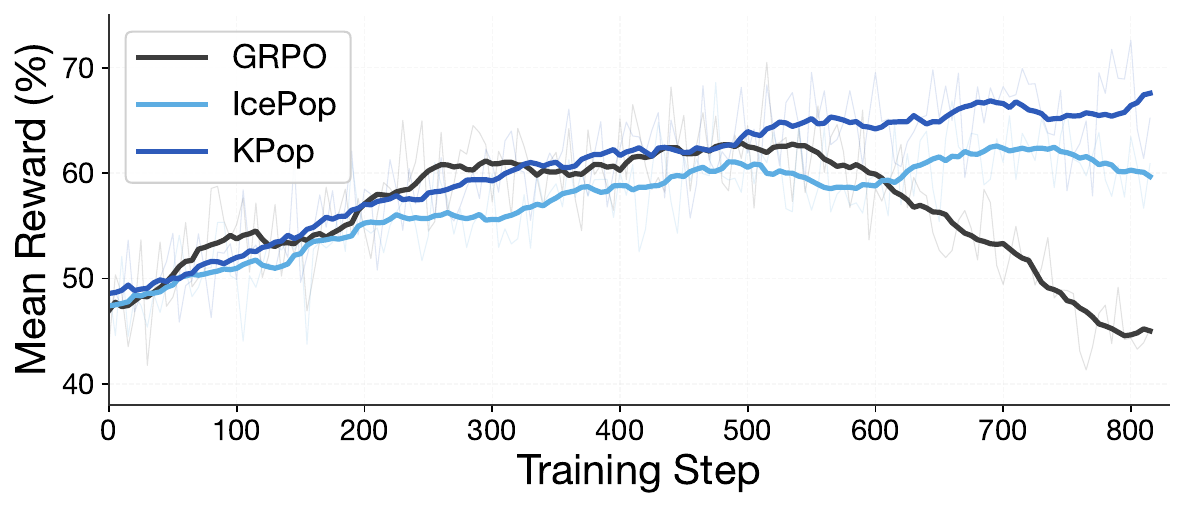}\hfill
  \includegraphics[width=0.27\textwidth]{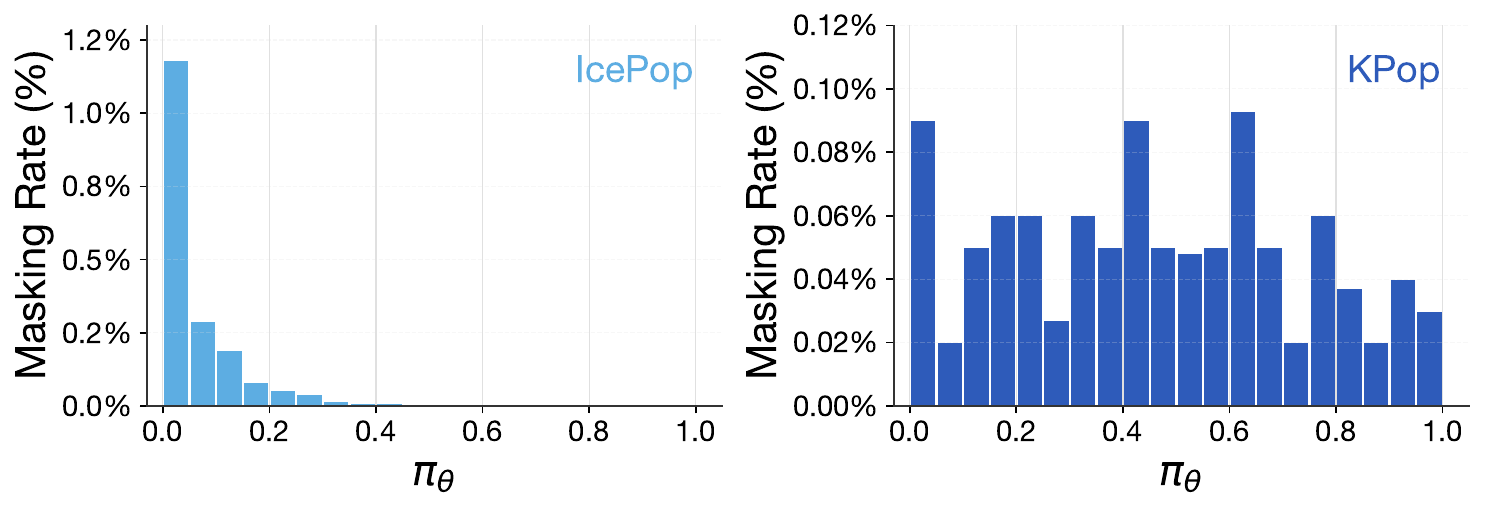}\hfill
  \includegraphics[width=0.215\textwidth]{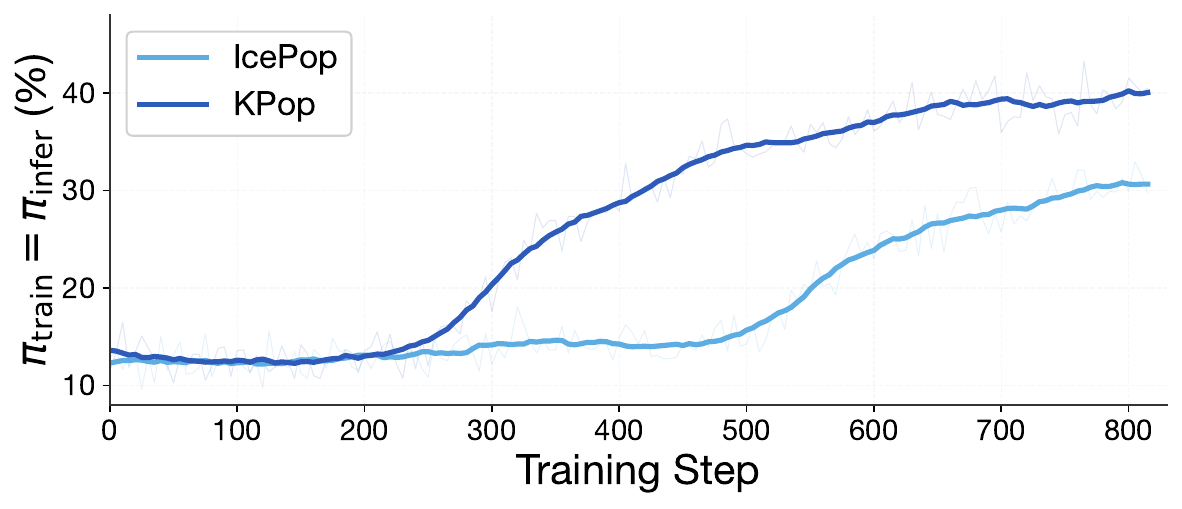}
  \caption{Ring-mini (MoE). From left: AIME 2025 accuracy, smoothed training reward, masking rate by token-probability bin, and fraction of tokens with exact train/inference agreement. GRPO becomes unstable after step 400; IcePop is stable but plateaus and concentrates masking on rare tokens; \ours{} masks evenly across bins, keeps about $2\times$ more exactly matching tokens, and reaches the highest accuracy.}
  \label{fig:moe_main}
\end{figure}

\textbf{Ring-mini.} \ours{} ($\delta{=}0.5$) reaches about 71\% AIME 2025 accuracy by step 200 and stays above 69\% (Figure~\ref{fig:moe_main}). GRPO becomes unstable after step 400, while IcePop stabilizes training but plateaus at 65--67\%. The masking statistics match the analysis: IcePop masks over 1.2\% of tokens with $p_t < 0.05$ and almost none with $p_t > 0.4$, whereas \ours{} spreads masking across probability levels and retains about twice as many tokens on which the two engines agree exactly. \ours{} thus removes corrupted tokens selectively rather than pruning rare ones indiscriminately.

\begin{table}[t]
\caption{Ring-flash-2.0 (100B total, 6.1B active MoE), best checkpoint (\%).}
\label{tab:flash}
\centering
\small
\begin{tabular}{@{}lcccc@{}}
\toprule
Method & AIME25 & HMMT25 & LiveCodeBench v6 & ARC-AGI-2 \\
\midrule
IcePop                                 & 87.97 & 75.72 & 73.95 & 5.69 \\
\ours, one-sided, $\delta{=}0.75$      & 88.85 & 78.69 & 74.67 & 8.53 \\
\ours, symmetric, $\delta{=}0.75$      & 88.75 & 78.58 & 75.33 & \textbf{9.88} \\
\ours, symmetric, $\delta{=}2.0$       & \textbf{90.16} & \textbf{79.42} & \textbf{75.50} & 6.44 \\
\bottomrule
\end{tabular}
\end{table}

\textbf{Ring-flash (100B).} At larger scale and across domains, symmetric \ours{} with $\delta{=}0.75$ outperforms IcePop on all four benchmarks, including code (+1.4) and abstract reasoning (+4.2), and $\delta{=}2.0$ gives the best mathematics and code scores (Table~\ref{tab:flash}). Both symmetric runs remain stable while filtering more than 30\% of tokens.

\subsection{Ablations: Symmetry and $\delta$}
\label{sec:ablation}

\textbf{What the symmetry ablation supports.} On the dense model (Appendix Figure~\ref{fig:ablation}), one-sided variants are competitive at some stages. This is expected: by Proposition~\ref{prop:asym_leak} the two KL directions differ only at third order in $|p_t-q_t|$, so when mismatch is small both masks accept nearly the same tokens. Its clear effect is on stability: one-sided variants show larger, spikier gradient norms (Appendix Figure~\ref{fig:ablation}(b)), since the tokens they alone accept have extreme one-directional ratios. Where mismatch is heavier, symmetry also pays off in accuracy: on the Ring-flash MoE, symmetric $\delta{=}0.75$ beats the one-sided variant by 0.7 on LiveCodeBench and 1.4 on ARC-AGI-2 while matching it on mathematics (Table~\ref{tab:flash}).

\textbf{Effect of $\delta$.} On the dense model, tightening from $\delta{=}2.0$ to $0.75$ improves accuracy, and the $\delta{=}2.0$ curve declines after about 750 steps (Appendix Figure~\ref{fig:ablation}(c)). Theorem~\ref{thm:sym_kl_twoside} suggests why: with $\delta{=}2.0$ the admitted gap $\sqrt{2\delta p(1-p)}$ reaches $1$ at $p{=}0.5$, so the mask barely filters intermediate- and high-probability tokens, and the mismatch it admits can accumulate over long training. On Ring-flash, however, $\delta{=}2.0$ is best on three of four benchmarks, so the best $\delta$ depends on the model's discrepancy scale.

\textbf{Choosing $\delta$.} $\delta$ bounds engine discrepancy in a probability-normalized unit, so it transfers better than a ratio window: $\delta{=}0.75$ works on both the dense 4B model and the 100B MoE, and Ring-mini selects $0.5$. In practice we recommend recording the symmetric binary KL of all tokens in a short pilot run, setting $\delta$ near the knee of its distribution, and validating a small neighboring grid. Smaller $\delta$ filters more strictly; larger $\delta$ retains more tokens.

\section{Related Work}
\label{sec:related}

\textbf{RL for LLMs and decoupled systems.}
RLVR with GRPO~\citep{shao2024deepseekmath,guo2025deepseek} avoids the value network of PPO~\citep{schulman2017ppo,ouyang2022instructgpt}. Production systems generate with vLLM~\citep{kwon2023efficient} or SGLang~\citep{zheng2024sglang} and train with Megatron-LM~\citep{shoeybi2019megatron,yan2025megatronmoe}; the resulting inference--training mismatch is a recognized cause of RL collapse~\citep{liu2025rlcollapse}.

\textbf{IS corrections and MoE routing.}
V-trace~\citep{espeholt2018vtrace} and Retrace~\citep{munos2016retrace} truncate IS ratios for staleness. For engine mismatch, TIS~\citep{miniRL2025} caps $\piold(y_t)/\pimu(y_t)$, and Seq-MIS and Geo-MIS~\citep{li2025trm} mask at the sequence level; all use ratio cuts that ignore the probability-dependent noise of \S\ref{sec:theory}. MoE models~\citep{fedus2022switch,jiang2024mixtral} amplify mismatch through routing. R3~\citep{ma2025r3} replays inference-time routing in the training engine, which removes routing flips at extra communication cost but not other numerical discrepancy; token-level masks such as \ours{} are complementary.

\textbf{Trust regions and binary KL.}
KL trust regions originate in TRPO~\citep{schulman2015trpo}. DPPO~\citep{qi2025dppo} replaces PPO's ratio clip with a divergence constraint, including a sampled-token binary KL, between the old and current training policies; TRM~\citep{li2025trm} derives sequence-level trust-region bounds. \ours{} does not claim binary KL itself as new. Its contribution is a symmetric, advantage-independent binary KL between the \emph{training and inference engines}, with a tolerance derived from the softmax noise structure, a proof that symmetry is needed, and a demonstration that it complements update trust regions (\S\ref{sec:dppo}).

\section{Conclusion and Limitations}
\label{sec:conclusion}
Constant-ratio masks such as IcePop stabilize decoupled RLVR but over-mask rare tokens, because softmax normalization makes engine noise on the log-ratio proportional to each token's gradient norm. \ours{} replaces the ratio with a symmetric binary KL whose tolerance adapts to token probability, at $O(1)$ cost per token. It filters engine mismatch, an error that update trust regions such as DPPO do not see, and composes with them. Across a dense model and two MoE models up to 100B parameters, \ours{} retains more exploratory signal, trains stably, and improves accuracy.

\textbf{Limitations.}
(i) Each configuration is trained once with a shared seed; Avg@32 reduces evaluation variance but does not measure run-to-run variance. %
(ii) We show which tokens each mask removes but do not run a stepwise matched-masking-rate comparison, which needs an adaptive IcePop threshold and full retraining.
(iii) The best $\delta$ is model-dependent (0.5--2.0); we give a selection procedure, not a universal value.
(iv) The first-order analysis of \S\ref{sec:theory} does not model routing flips; the mask itself is exact.
(v) We train DPPO only on the dense model; MoE comparisons and the composed estimator (Eq.~\ref{eq:comb}) are future work. (vi) Binary KL ignores redistribution among unsampled tokens, which does not affect the sampled-token weight (Appendix~\ref{app:bernoulli_vs_full}).

\subsubsection*{Reproducibility Statement}
Section~\ref{sec:setup_exp} lists models, data, evaluation protocol, baselines with their hyperparameters, and training infrastructure. Algorithm~\ref{alg:kpop} gives the \ours{} loss, and Eqs.~\eqref{eq:dppo}--\eqref{eq:comb} formalize DPPO and the composed estimator. All proofs are in Appendix~\ref{app:proofs}, and the empirical verification protocol for Lemma~\ref{lem:hetero_noise} is in Appendix~\ref{app:verification_detail}. All models and training data except the Ring-flash RLVR mixture are public. We will release code upon acceptance. %

\subsubsection*{Ethics Statement}
This work improves the numerical stability of reinforcement-learning fine-tuning for language models. It involves no human subjects or personal data, and we do not foresee risks beyond those of LLM training in general.

\subsubsection*{AI Use Statement}
We used generative AI tools to assist with manuscript writing and polishing, literature search, and research execution, including assistance with experiment code, analysis, and figure drafting. Verification included code review and tests, checks of reported numbers against training and evaluation logs, and symbolic checks of the derivations. The authors take responsibility for the final manuscript, methods, and reported results.

\bibliography{references}

\begin{thebibliography}{21}
\providecommand{\natexlab}[1]{#1}
\providecommand{\url}[1]{\texttt{#1}}
\expandafter\ifx\csname urlstyle\endcsname\relax
  \providecommand{\doi}[1]{doi: #1}\else
  \providecommand{\doi}{doi: \begingroup \urlstyle{rm}\Url}\fi

\bibitem[Espeholt et~al.(2018)Espeholt, Soyer, Munos,
  et~al.]{espeholt2018vtrace}
Lasse Espeholt, Hubert Soyer, Remi Munos, et~al.
\newblock {IMPALA}: Scalable distributed deep-{RL} with importance weighted
  actor-learner architectures.
\newblock In \emph{ICML}, 2018.

\bibitem[Fedus et~al.(2022)Fedus, Zoph, and Shazeer]{fedus2022switch}
William Fedus, Barret Zoph, and Noam Shazeer.
\newblock Switch transformers: Scaling to trillion parameter models with simple
  and efficient sparsity.
\newblock \emph{JMLR}, 23\penalty0 (1):\penalty0 5232--5270, 2022.

\bibitem[Guo et~al.(2025)Guo, Yang, Zhang, et~al.]{guo2025deepseek}
Daya Guo, Dejian Yang, Haowei Zhang, et~al.
\newblock {DeepSeek-R1}: Incentivizing reasoning capability in {LLMs} via
  reinforcement learning.
\newblock \emph{arXiv:2501.12948}, 2025.

\bibitem[Jiang et~al.(2024)Jiang, Sablayrolles, Roux, et~al.]{jiang2024mixtral}
Albert~Q. Jiang, Alexandre Sablayrolles, Antoine Roux, et~al.
\newblock Mixtral of experts.
\newblock \emph{arXiv:2401.04088}, 2024.

\bibitem[Kwon et~al.(2023)Kwon, Li, Zhuang, et~al.]{kwon2023efficient}
Woosuk Kwon, Zhuohan Li, Siyuan Zhuang, et~al.
\newblock Efficient memory management for large language model serving with
  {PagedAttention}.
\newblock In \emph{SOSP}, 2023.

\bibitem[Li et~al.(2025)Li, Liu, Xu, et~al.]{li2025trm}
Yingru Li, Jiacai Liu, Jiawei Xu, et~al.
\newblock Trust region masking for long-horizon {LLM} reinforcement learning.
\newblock \emph{arXiv:2512.23075}, 2025.

\bibitem[Liu et~al.(2025)Liu, Li, Fu, Wang, Liu, and Shen]{liu2025rlcollapse}
Jiacai Liu, Yingru Li, Yuqian Fu, Jiawei Wang, Qian Liu, and Yu~Shen.
\newblock When speed kills stability: Demystifying {RL} collapse from the
  training-inference mismatch.
\newblock \url{https://richardli.xyz/rl-collapse}, September 2025.

\bibitem[Ma et~al.(2025)Ma, Zhang, Zhao, Song, Wang, Sui, and Luo]{ma2025r3}
Wenhan Ma, Hailin Zhang, Liang Zhao, Yifan Song, Yudong Wang, Zhifang Sui, and
  Fuli Luo.
\newblock Stabilizing {MoE} reinforcement learning by aligning training and
  inference routers.
\newblock \emph{arXiv:2510.11370}, 2025.

\bibitem[Munos et~al.(2016)Munos, Stepleton, Harutyunyan, and
  Bellemare]{munos2016retrace}
R\'{e}mi Munos, Tom Stepleton, Anna Harutyunyan, and Marc~G. Bellemare.
\newblock Safe and efficient off-policy reinforcement learning.
\newblock In \emph{NeurIPS}, 2016.

\bibitem[Ouyang et~al.(2022)Ouyang, Wu, Jiang, et~al.]{ouyang2022instructgpt}
Long Ouyang, Jeff Wu, Xu~Jiang, et~al.
\newblock Training language models to follow instructions with human feedback.
\newblock In \emph{NeurIPS}, 2022.

\bibitem[Qi et~al.(2026)Qi, Zhou, Liu, et~al.]{qi2025dppo}
Penghui Qi, Xiangxin Zhou, Zichen Liu, et~al.
\newblock Rethinking the trust region in {LLM} reinforcement learning.
\newblock \emph{arXiv:2602.04879}, 2026.

\bibitem[Schulman et~al.(2015)Schulman, Levine, Abbeel, Jordan, and
  Moritz]{schulman2015trpo}
John Schulman, Sergey Levine, Pieter Abbeel, Michael Jordan, and Philipp
  Moritz.
\newblock Trust region policy optimization.
\newblock In \emph{ICML}, 2015.

\bibitem[Schulman et~al.(2017)Schulman, Wolski, Dhariwal, Radford, and
  Klimov]{schulman2017ppo}
John Schulman, Filip Wolski, Prafulla Dhariwal, Alec Radford, and Oleg Klimov.
\newblock Proximal policy optimization algorithms.
\newblock \emph{arXiv:1707.06347}, 2017.

\bibitem[Shao et~al.(2024)Shao, Wang, Zhu, et~al.]{shao2024deepseekmath}
Zhihong Shao, Peiyi Wang, Qihao Zhu, et~al.
\newblock {DeepSeekMath}: Pushing the limits of mathematical reasoning in open
  language models.
\newblock \emph{arXiv:2402.03300}, 2024.

\bibitem[Shoeybi et~al.(2019)Shoeybi, Patwary, Puri,
  et~al.]{shoeybi2019megatron}
Mohammad Shoeybi, Mostofa Patwary, Raul Puri, et~al.
\newblock Megatron-{LM}: Training multi-billion parameter language models using
  model parallelism.
\newblock \emph{arXiv:1909.08053}, 2019.

\bibitem[Yan et~al.(2026)]{yan2025megatronmoe}
Zijie Yan et~al.
\newblock Scalable training of mixture-of-experts models with {Megatron Core}.
\newblock \emph{arXiv:2603.07685}, 2026.

\bibitem[Yang et~al.(2025)]{qwen3}
An~Yang et~al.
\newblock Qwen3 technical report.
\newblock \emph{arXiv:2505.09388}, 2025.

\bibitem[Yu et~al.(2025)Yu, Zhang, Zhu, Yuan, Zuo, Yue, Fan, Liu, Liu, Liu,
  Lin, Lin, Ma, Sheng, Tong, Zhang, Zhang, Zhang, Zhu, Zhu, Chen, Chen, Wang,
  Yu, Dai, Song, Wei, Zhou, Liu, Ma, Zhang, Yan, Qiao, Wu, and
  Wang]{yu2025dapo}
Qiying Yu, Zheng Zhang, Ruofei Zhu, Yufeng Yuan, Xiaochen Zuo, Yu~Yue, Tiantian
  Fan, Gaohong Liu, Lingjun Liu, Xin Liu, Haibin Lin, Zhiqi Lin, Bole Ma,
  Guangming Sheng, Yuxuan Tong, Chi Zhang, Mofan Zhang, Wang Zhang, Hang Zhu,
  Jinhua Zhu, Jiaze Chen, Jiangjie Chen, Chengyi Wang, Hongli Yu, Weinan Dai,
  Yuxuan Song, Xiangpeng Wei, Hao Zhou, Jingjing Liu, Wei-Ying Ma, Ya-Qin
  Zhang, Lin Yan, Mu~Qiao, Yonghui Wu, and Mingxuan Wang.
\newblock {DAPO}: An open-source {LLM} reinforcement learning system at scale.
\newblock \emph{arXiv:2503.14476}, 2025.

\bibitem[Zhao et~al.(2025)Zhao, Liu, Xu, et~al.]{zhao2025icepop}
Xin Zhao, Yongkang Liu, Kuan Xu, et~al.
\newblock Small leak can sink a great ship --- boost {RL} training on {MoE}
  with {IcePop}!
\newblock \url{https://ringtech.notion.site/icepop}, 2025.

\bibitem[Zheng et~al.(2025)Zheng, Dang, Yu, et~al.]{miniRL2025}
Chujie Zheng, Kai Dang, Bowen Yu, et~al.
\newblock Stabilizing reinforcement learning with {LLMs}: Formulation and
  practices.
\newblock \emph{arXiv:2512.01374}, 2025.

\bibitem[Zheng et~al.(2024)Zheng, Yin, Xie, et~al.]{zheng2024sglang}
Lianmin Zheng, Liangsheng Yin, Zhiqiang Xie, et~al.
\newblock {SGLang}: Efficient execution of structured language model programs.
\newblock \emph{arXiv:2312.07104}, 2024.

\end{thebibliography}
\bibliographystyle{iclr2027_conference}

\appendix
\section{Proofs}
\label{app:proofs}

\subsection{Proof of Lemma~\ref{lem:hetero_noise} (Heteroscedastic Token Divergence)}
\label{app:proof_hetero}

\begin{proof}
By Eq.~\eqref{eq:eps_eff}, to first order
$\log(p_y/q_y) \approx -\xi_{y} + \sum_j p_j \xi_j = -\langle \mathbf{e}_y - \mathbf{p}, \boldsymbol{\xi}\rangle$.
For i.i.d.\ zero-mean $\xi_j$ with variance $\sigma^2$, the variance of a linear form $\langle \mathbf{a}, \boldsymbol{\xi}\rangle$ is $\sigma^2\|\mathbf{a}\|^2$, so
$\mathrm{Var}[\log(p_y/q_y) \mid \mathbf{p}] = \sigma^2\|\mathbf{e}_y - \mathbf{p}\|^2 = \sigma^2\bigl((1-p)^2 + \sum_{j\neq y} p_j^2\bigr)$,
which is Eq.~\eqref{eq:var_exact_final}. The approximation $\mathrm{Std} \approx \sigma(1-p)$ follows when $\mathcal R \ll (1-p)^2$. Finally, $\nabla_{\mathbf{z}}\log p_y = \mathbf{e}_y - \mathbf{p}$ by differentiating the log-softmax.
\end{proof}

\subsection{Proof of Proposition~\ref{prop:kl_logit_local} (Local Log-Ratio Form)}
\label{app:proof_prop1}

\begin{proof}
Write $q = p\,e^{-\ell}$. Then $q - p = -p\ell + \tfrac{p}{2}\ell^2 + O(p|\ell|^3)$,
so $(q{-}p)^2 = p^2\ell^2 + O(p^2|\ell|^3)$.
The quadratic term of the binary KL is
$\KLB{p}{q} = (q{-}p)^2/[2p(1{-}p)] + O(|q{-}p|^3)$ (Appendix~\ref{app:taylor_detail}).
Substituting gives $\KLB{p}{q} = \frac{p}{2(1-p)}\ell^2 + O(|\ell|^3)$, and
rearranging the leading term yields Eq.~\eqref{eq:kl_logit_bound}.
\end{proof}

\subsection{Proof of Proposition~\ref{prop:asym_leak} (Directional Leakage)}
\label{app:proof_asym_leak}

\begin{proof}
Let $f(q) = \KLB{q}{p} - \KLB{p}{q}$ for fixed $p$. Expanding both divergences around $q=p$ (Appendix~\ref{app:taylor_detail}), the quadratic terms coincide and
$f(p+\Delta) = \frac{1-2p}{6p^2(1-p)^2}\Delta^3 + O(\Delta^4)$.
For $p < \frac{1}{2}$ and $\Delta > 0$ small, the leading term is positive, so $\KLB{q}{p} > \KLB{p}{q}$.
By continuity, any $\delta$ in the non-empty interval $[\KLB{p}{q}, \KLB{q}{p})$ satisfies $\KLB{p}{q} \leq \delta < \KLB{q}{p}$.
\end{proof}

\subsection{Proof of Theorem~\ref{thm:sym_kl_twoside} (Two-Sided Control)}
\label{app:proof_sym_kl}

\begin{proof}
The quadratic approximation of $\KLB{p}{q} \leq \delta$ gives
$|p - q| \leq \sqrt{2\delta\,p(1{-}p)}$, and that of
$\KLB{q}{p} \leq \delta$ gives
$|p - q| \leq \sqrt{2\delta\,q(1{-}q)}$.
Both hold under the symmetric mask, which yields the stated bound.
\end{proof}

\subsection{Proofs of Propositions~\ref{prop:dppo_blind} and~\ref{prop:dppo_anchor} (DPPO)}
\label{app:proof_dppo}

\begin{proof}
Proposition~\ref{prop:dppo_blind}: every quantity in Eq.~\eqref{eq:dppo} ($d_t$, the comparisons $u_t \lessgtr p_t$, $A_t$, and the weight $\min(u_t/p_t,c)$) is a function of $(p_t,u_t,A_t)$. At $u_t = p_t$, $d_t = \KLB{p_t}{p_t} = 0 \le \kappa_\pm$, so $m^{\mathrm{DPPO}}_t = 1$.
Proposition~\ref{prop:dppo_anchor}: replacing the anchor $p_t$ by $q_t$ and setting $u_t = p_t$ turns $d_t$ into $\KLB{q_t}{p_t}$ and the escape conditions into $p_t \le q_t$ (for $A_t>0$) and $p_t \ge q_t$ (for $A_t<0$), i.e.\ $\mathrm{sign}(A_t)(p_t-q_t)\le 0$. The escape condition does not involve the size of the mismatch, and the weight becomes $\min(p_t/q_t,c)$.
\end{proof}

\section{Additional Technical Details}
\label{app:technical}

\subsection{DPPO and \ours{} at a Glance}
\label{app:dppo_table}

\begin{table}[h]
\caption{DPPO and \ours{} use binary KL on different probability pairs, for different purposes.}
\label{tab:dppo_concept}
\centering
\small
\begin{tabular}{@{}lll@{}}
\toprule
 & DPPO & \ours \\
\midrule
Probabilities compared & $\piold$ vs.\ $\pitheta$ (both training engine) & $\piold$ (training) vs.\ $\pimu$ (inference) \\
Error controlled & policy-update drift & inference--training engine mismatch \\
Depends on advantage sign & yes (one-sided per sign) & no (two-sided for every token) \\
At $u_t = p_t$ & every token passes & large $p_t$--$q_t$ mismatch still rejected \\
Role & optimization trust region & rollout reliability filter \\
\bottomrule
\end{tabular}
\end{table}

\subsection{Higher-Order Expansion and Routing Flips}
\label{app:higher_order}

Let $J \sim \mathbf{p}$ index the vocabulary and $\bar\xi = \E_{J}[\xi_J]$. The exact identity in Eq.~\eqref{eq:eps_eff} has the cumulant expansion
\begin{equation}
  \log\frac{p_y}{q_y}
  = -\xi_y + \log \E_J\!\left[e^{\xi_J}\right]
  = -\xi_y + \bar\xi
  + \frac{1}{2}\sum_j p_j(\xi_j-\bar\xi)^2
  + \frac{1}{6}\sum_j p_j(\xi_j-\bar\xi)^3
  + O(\|\boldsymbol{\xi}\|^4).
  \label{eq:higher_order}
\end{equation}
The first-order term gives Lemma~\ref{lem:hetero_noise}; the higher-order terms depend on the whole perturbation vector and are not observable from $(p_t, q_t)$. When routing is unchanged, the perturbation is small and the first-order prediction matches the measured noise ($R^2{=}0.89$ on MoE tokens, Appendix~\ref{app:verification_detail}). When routing flips, the perturbation is large and the expansion loses accuracy; measured noise for these tokens is higher and largely independent of $p$. This affects only the explanation, not the algorithm: \ours{} evaluates the exact binary KL in both directions for every token, so routing flips introduce no approximation error into the mask, and they are exactly the large-discrepancy tokens it rejects.

\subsection{Empirical Verification Details}
\label{app:verification_detail}

\begin{figure}[h]
  \centering
  \includegraphics[width=\linewidth]{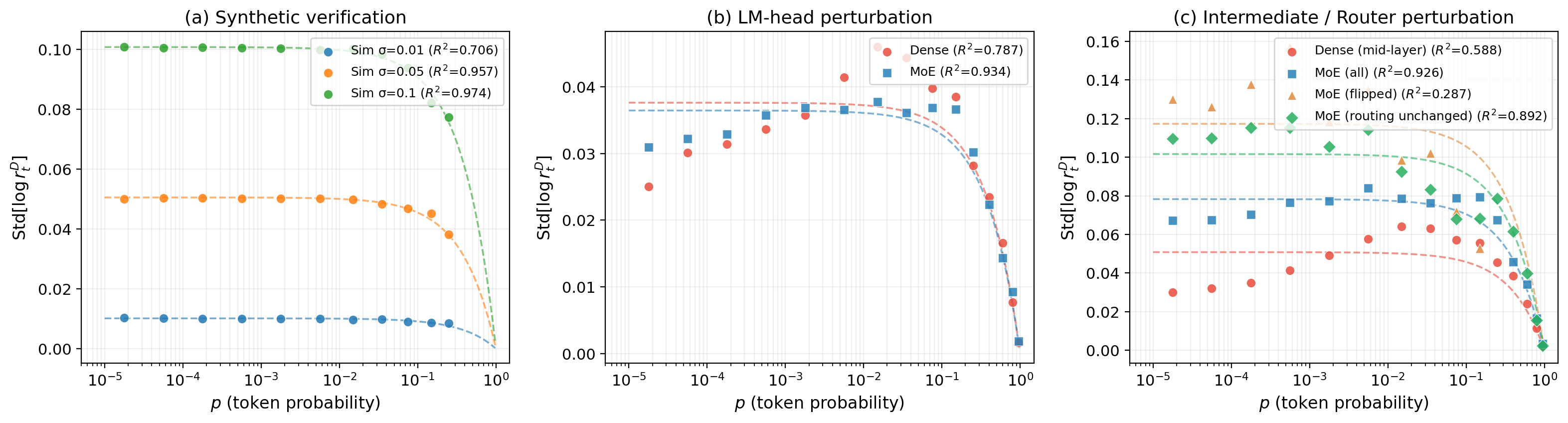}
  \caption{Empirical verification of Lemma~\ref{lem:hetero_noise}.
  $\mathrm{Std}[\log(\piold/\pimu)]$ vs.\ token probability $p$ (log scale).
  Dashed lines show the prediction $\hat\sigma(1-p)$.
  \textbf{(a)}~Synthetic perturbations.
  \textbf{(b)}~LM-head perturbation on dense and MoE models.
  \textbf{(c)}~Deeper perturbation with MoE routing decomposition.}
  \label{fig:theory_verification}
\end{figure}

We verify the predicted scaling $\mathrm{Std}[\log(\piold/\pimu)] \propto (1-p)$ under three progressively realistic settings on Qwen3-8B (dense) and Qwen3-30B-A3B (MoE). For each setting, we bin tokens by probability $p$, compute the empirical standard deviation within each bin, fit $\hat\sigma(1-p)$ by least squares, and report the coefficient of determination $R^2$.

\textbf{(a) Synthetic.} Gaussian hidden-state noise at $\sigma\in\{0.01,0.05,0.1\}$ applied to the final hidden states before the LM head. The empirical standard deviation decreases monotonically with $p$ and fits $\hat\sigma(1-p)$ with $R^2 \in [0.71, 0.97]$.

\textbf{(b) LM-head.} Perturbing the final hidden states of real models and reprojecting through the LM head gives $R^2{=}0.79$ (dense) and $0.93$ (MoE), so the $(1-p)$ dependence survives the correlations introduced by $W_{\mathrm{LM}}$.

\textbf{(c) Intermediate layers.} Perturbations at intermediate layers degrade the dense fit ($R^2{=}0.59$) because of nonlinear amplification in later layers. For MoE, tokens with unchanged routing follow the prediction closely ($R^2{=}0.89$), while routing-flipped tokens have a higher, largely probability-independent noise floor ($R^2{=}0.29$). The aggregate fit remains strong ($R^2{=}0.93$) because unchanged-routing tokens dominate.

\subsection{Error Bound for the Combined-Ratio Implementation}
\label{app:combined_ratio}

Our implementation clips the combined ratio $u_t/q_t$ (Algorithm~\ref{alg:kpop}) instead of applying $p_t/q_t$ and clipping $u_t/p_t$ separately as in Eq.~\eqref{eq:kpop_loss}.

\begin{lemma}
Under symmetric \ours, the difference between the combined-clip and decomposed token losses satisfies
$|L^{\mathrm{comb}}_t - L^{\mathrm{dec}}_t|
\leq |A_t|(1{+}\epsilon_{+})\sqrt{2\delta(1{-}p_t)/p_t}$ to leading order.
\end{lemma}

\subsection{Taylor Expansion Details}
\label{app:taylor_detail}

For $q = p + \Delta$,
\begin{align*}
\KLB{p}{q} &= \frac{\Delta^2}{2p(1-p)} + \frac{(2p-1)\,\Delta^3}{3p^2(1-p)^2} + O(\Delta^4), \\
\KLB{q}{p} &= \frac{\Delta^2}{2p(1-p)} + \frac{(2p-1)\,\Delta^3}{6p^2(1-p)^2} + O(\Delta^4).
\end{align*}
The quadratic term gives the heteroscedastic band of Theorem~\ref{thm:sym_kl_twoside}; the difference of the cubic terms gives Proposition~\ref{prop:asym_leak}.

\subsection{Binary KL vs.\ Full Categorical KL}
\label{app:bernoulli_vs_full}

Let $\mathbf{p}_{-y}$ and $\mathbf{q}_{-y}$ be the two engines' distributions over the vocabulary with token $y$ removed and renormalized. The chain rule for KL gives the exact decomposition
\begin{equation}
  \KL{\mathbf{p}}{\mathbf{q}}
  = \KLB{p_y}{q_y} + (1-p_y)\,\KL{\mathbf{p}_{-y}}{\mathbf{q}_{-y}}.
  \label{eq:kl_chain}
\end{equation}
The first term measures the discrepancy of the sampled event; the second measures only how probability is redistributed among tokens that were not sampled. The policy-gradient contribution of a sampled token is weighted by the system ratio $p_y/q_y$, which the first term determines exactly and the second does not affect: if $p_y = q_y$, the importance weight is exactly one, however the remaining mass is redistributed. Binary KL is therefore not a surrogate for full KL; it is the part of the full KL that the sampled-token importance weight depends on. It also needs only $O(1)$ inference-side information per token, whereas full KL requires the inference engine to store full-vocabulary distributions.

\begin{table}[h]
\centering
\small
\caption{What symmetric binary KL and full categorical KL control.}
\label{tab:bkl_vs_full}
\begin{tabular}{@{}lcc@{}}
\toprule
 & Symmetric binary KL & Full categorical KL \\
\midrule
Detects sampled-token probability mismatch & yes & yes \\
Detects redistribution among unsampled tokens & no & yes \\
Determines the sampled-token weight $p_y/q_y$ & yes & no \\
Inference-side storage per token & $O(1)$ & $O(V)$ \\
Can reject a token when only unsampled probabilities moved & no & yes \\
\bottomrule
\end{tabular}
\end{table}

A full-KL filter would therefore answer a different question (whether the two engines' whole next-token distributions agree), and could be added on top of \ours{}; we leave evaluating such a global filter to future work.

\subsection{Accuracy of the Quadratic Approximation}
\label{app:quadratic_accuracy}

\begin{figure}[h]
  \centering
  \includegraphics[width=\textwidth]{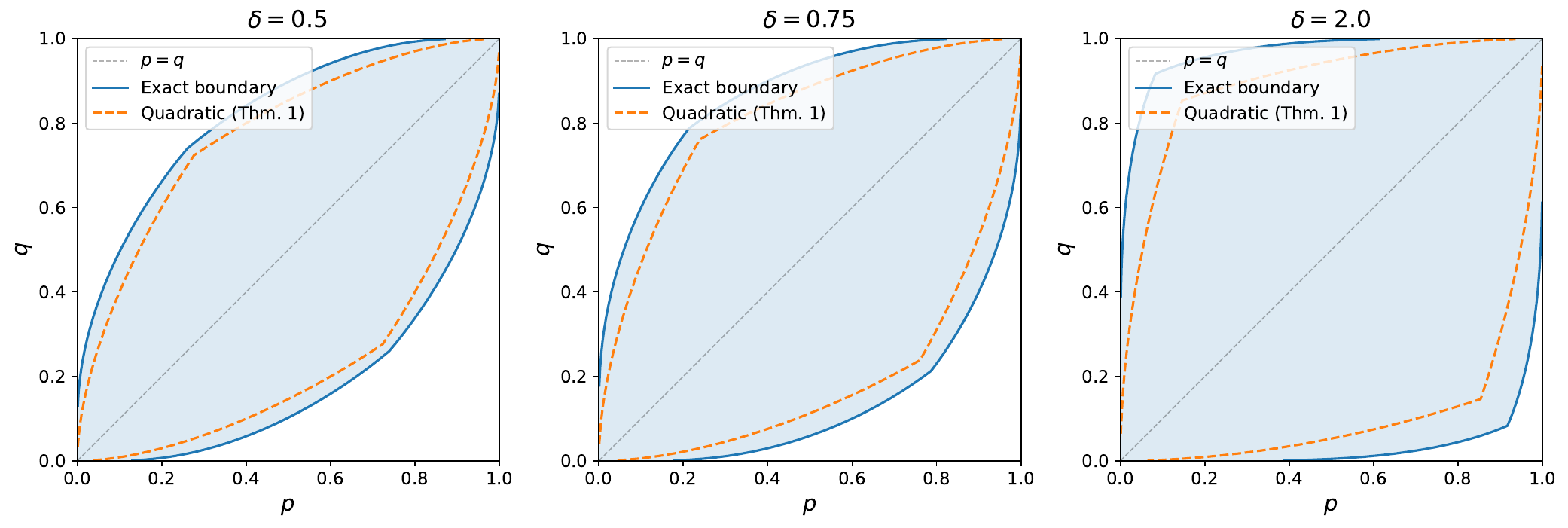}
  \caption{Exact symmetric binary KL acceptance boundary (solid) vs.\ the quadratic approximation of Theorem~\ref{thm:sym_kl_twoside} (dashed). The shaded region shows pairs $(p, q)$ accepted by the exact mask.}
  \label{fig:quadratic_accuracy}
\end{figure}

Theorem~\ref{thm:sym_kl_twoside} characterizes the \ours{} acceptance region under a quadratic approximation. Since the mask evaluates the exact binary KL (Definition~\ref{def:kpop}), the approximation affects only the interpretive bound, not the algorithm. Figure~\ref{fig:quadratic_accuracy} compares the exact boundary, obtained by solving $\max(\KLB{p}{q}, \KLB{q}{p}) = \delta$ numerically, against $|p - q| \leq \sqrt{2\delta\,p(1-p)}$ for $\delta \in \{0.5, 0.75, 2.0\}$. For $\delta \le 0.75$ the two boundaries nearly coincide. At $\delta = 2.0$ the exact region is strictly wider, so the theorem gives a conservative bound and never overstates the filtering strength of \ours.

\section{Additional Experimental Results}
\label{app:additional_exp}

\subsection{IcePop, TIS, and GRPO on Ring-mini}
\label{app:icepop_preliminary}

\begin{figure}[H]
  \centering
  \includegraphics[width=0.7\textwidth]{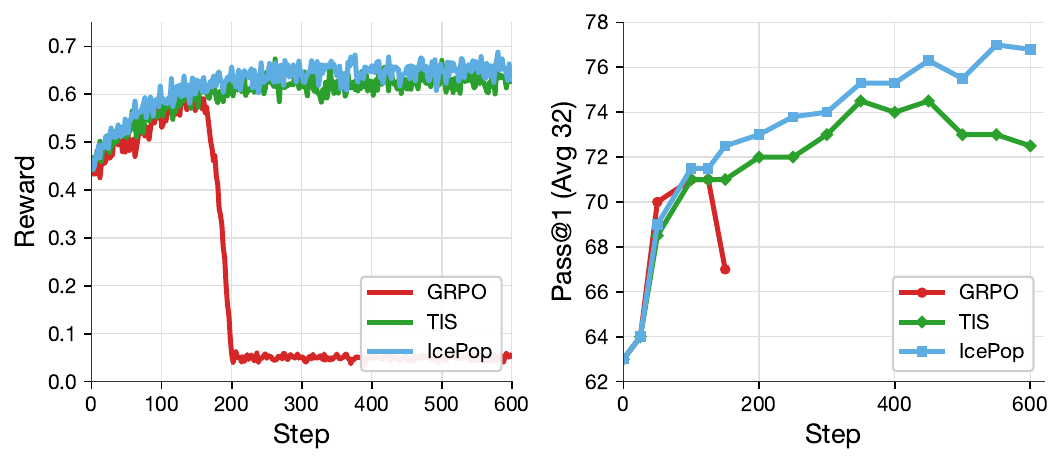}
  \caption{Training dynamics of IcePop, TIS, and vanilla GRPO on Ring-mini (MoE). \textbf{(Left)}~Training reward. GRPO collapses around step 170 (gradient explosion leads to NaN loss) while IcePop and TIS keep improving. \textbf{(Right)}~AIME 2025 accuracy (Avg@32). GRPO terminates early; IcePop reaches the best final accuracy.}
  \label{fig:icepop_preliminary}
\end{figure}

\subsection{Token Masking Across Training Steps}
\label{app:scatter_steps}

\begin{figure}[H]
  \centering
  \includegraphics[width=\textwidth, trim=0 0 0 28px, clip]{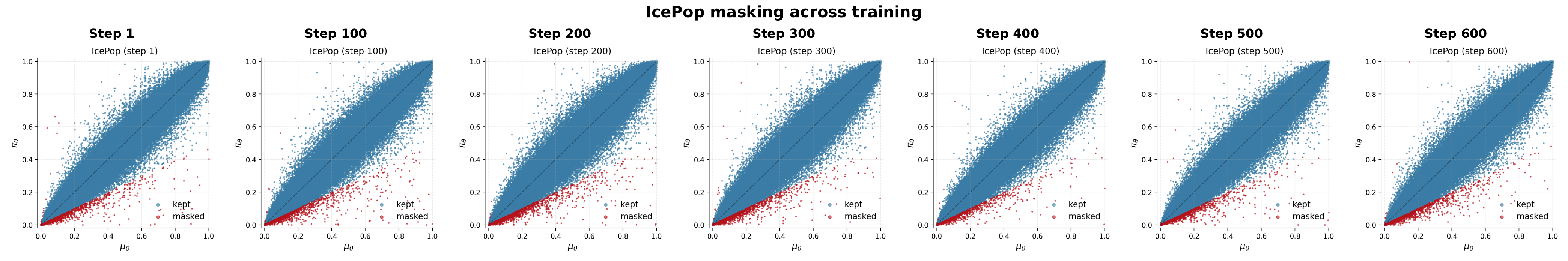}
  \caption{IcePop masking decisions across training steps. Red points (masked) remain concentrated in the low-probability region throughout training, confirming persistent over-masking of rare tokens.}
  \label{fig:scatter_icepop_steps}
\end{figure}

\begin{figure}[H]
  \centering
  \includegraphics[width=\textwidth, trim=0 0 0 28px, clip]{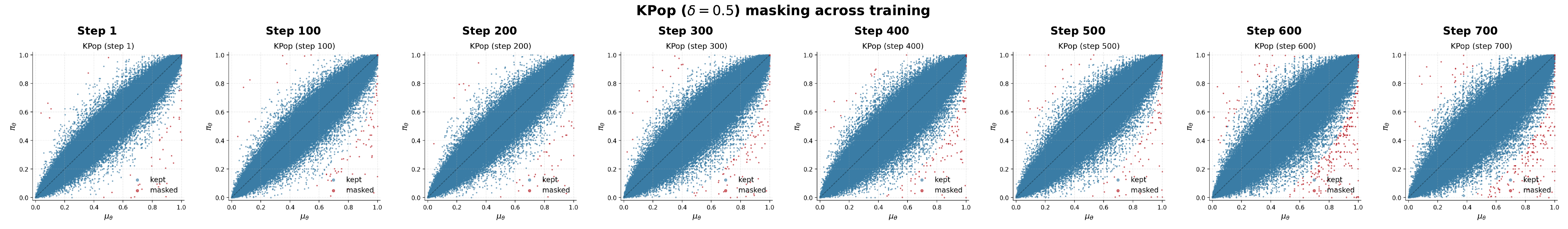}
  \caption{\ours{} ($\delta=0.5$) masking decisions across training steps. Masked tokens distribute uniformly along the acceptance boundary at all probability levels. As training progresses, the point cloud widens slightly due to policy drift, and \ours{} masks the outliers adaptively.}
  \label{fig:scatter_kpop05_steps}
\end{figure}

\begin{figure}[H]
  \centering
  \includegraphics[width=\textwidth, trim=0 0 0 28px, clip]{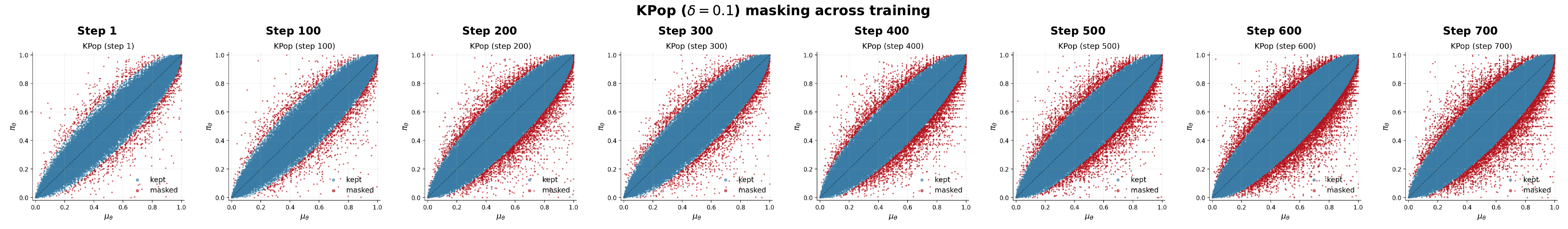}
  \caption{\ours{} ($\delta=0.1$) masking decisions across training steps. A tighter threshold masks more tokens overall, with the boundary contracting toward the diagonal.}
  \label{fig:scatter_kpop01_steps}
\end{figure}

\subsection{Dense Model Training Metrics}
\label{app:dense_additional}

\begin{figure}[H]
  \centering
  \begin{subfigure}{0.32\textwidth}
    \centering
    \includegraphics[width=\linewidth]{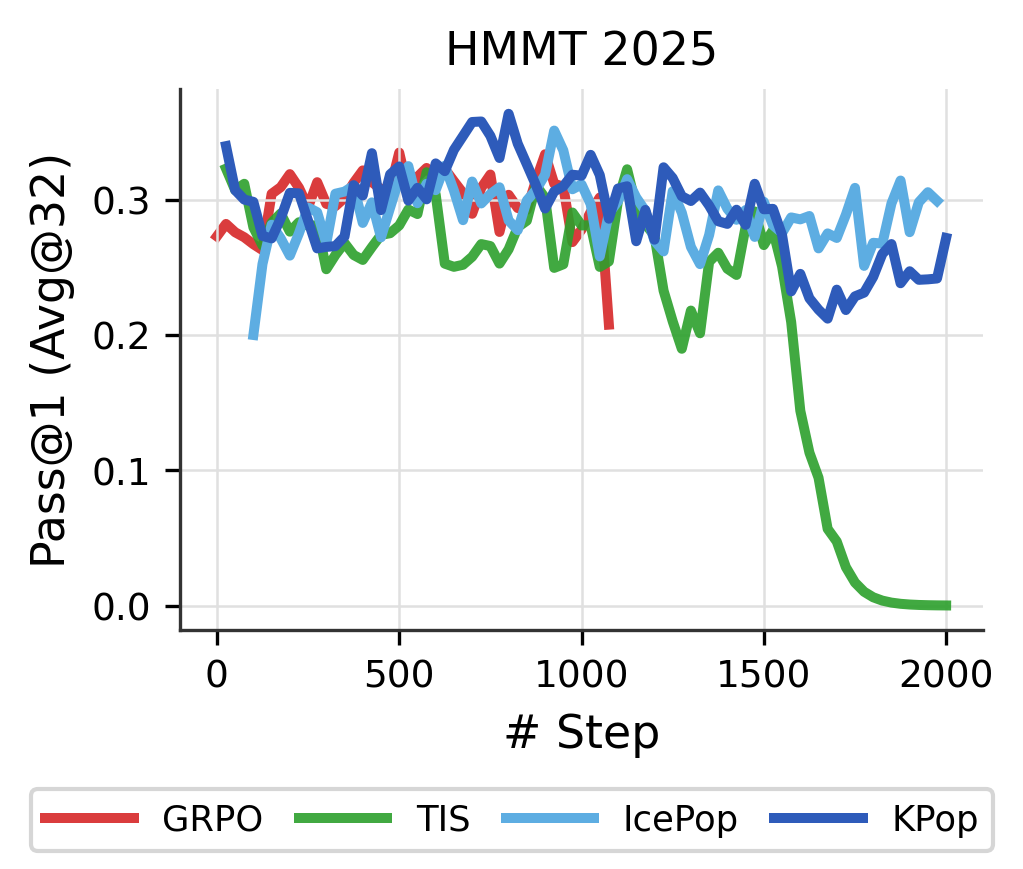}
    \caption{HMMT 2025}
  \end{subfigure}\hfill
  \begin{subfigure}{0.32\textwidth}
    \centering
    \includegraphics[width=\linewidth]{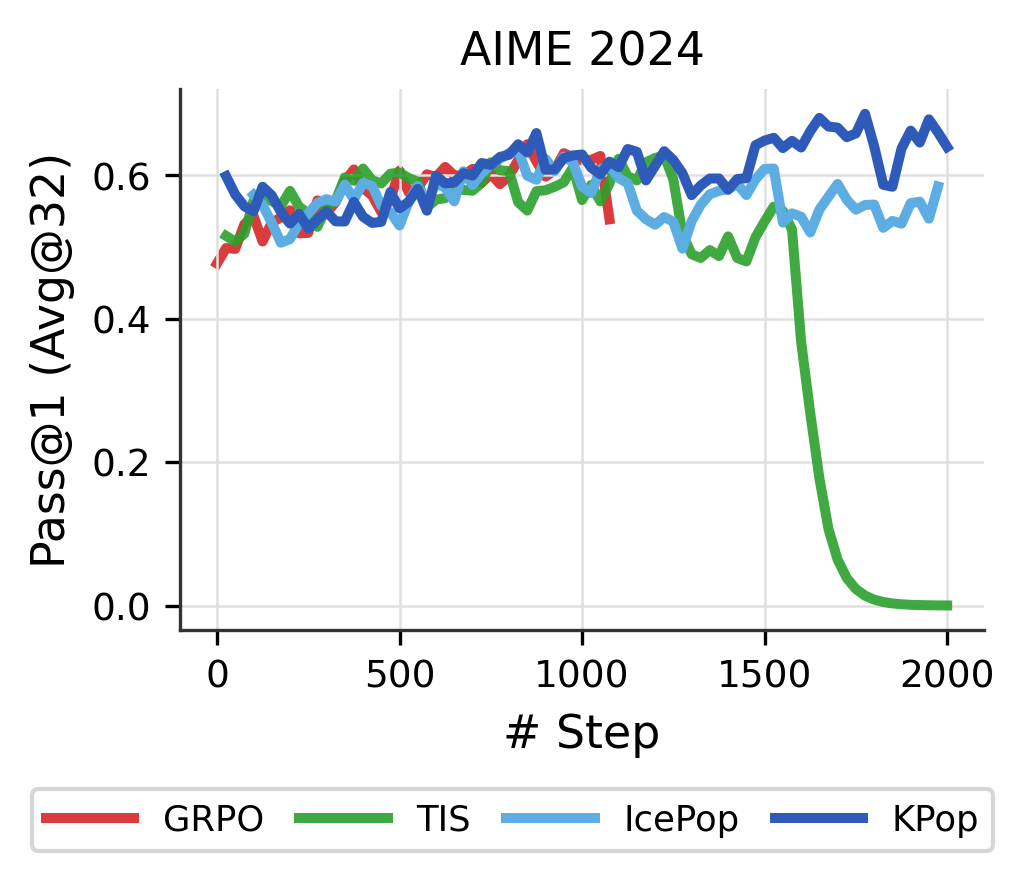}
    \caption{AIME 2024}
  \end{subfigure}\hfill
  \begin{subfigure}{0.32\textwidth}
    \centering
    \includegraphics[width=\linewidth]{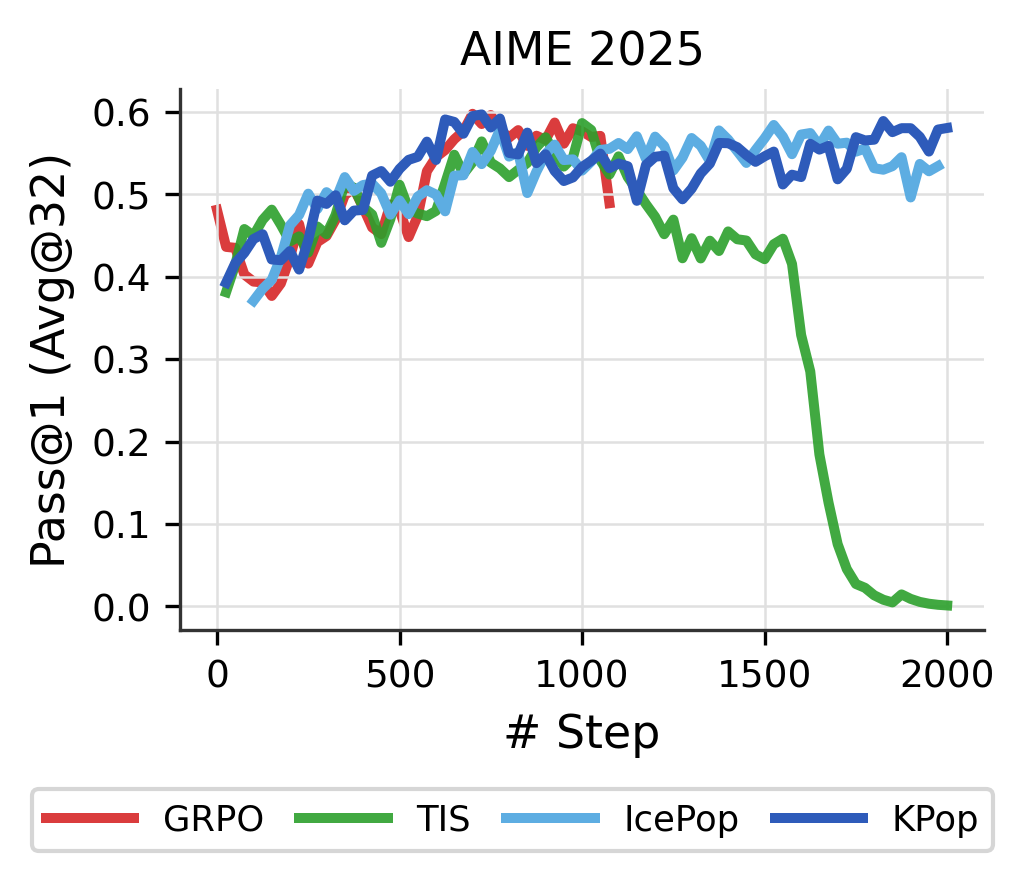}
    \caption{AIME 2025}
  \end{subfigure}
  \caption{Avg@32 on Qwen3-4B-Instruct (dense), EMA-smoothed ($\alpha{=}0.6$). \ours{} ($\delta{=}0.75$) is best among the methods shown on all three benchmarks; Geo-MIS collapses around step 800. Reward, gradient norm, and further baselines are in Appendix~\ref{app:dense_additional}.}
  \label{fig:dense_eval}
\end{figure}

\begin{figure}[H]
  \centering
  \begin{subfigure}{0.33\textwidth}
    \centering
    \includegraphics[width=\linewidth, trim=0 35px 0 0, clip]{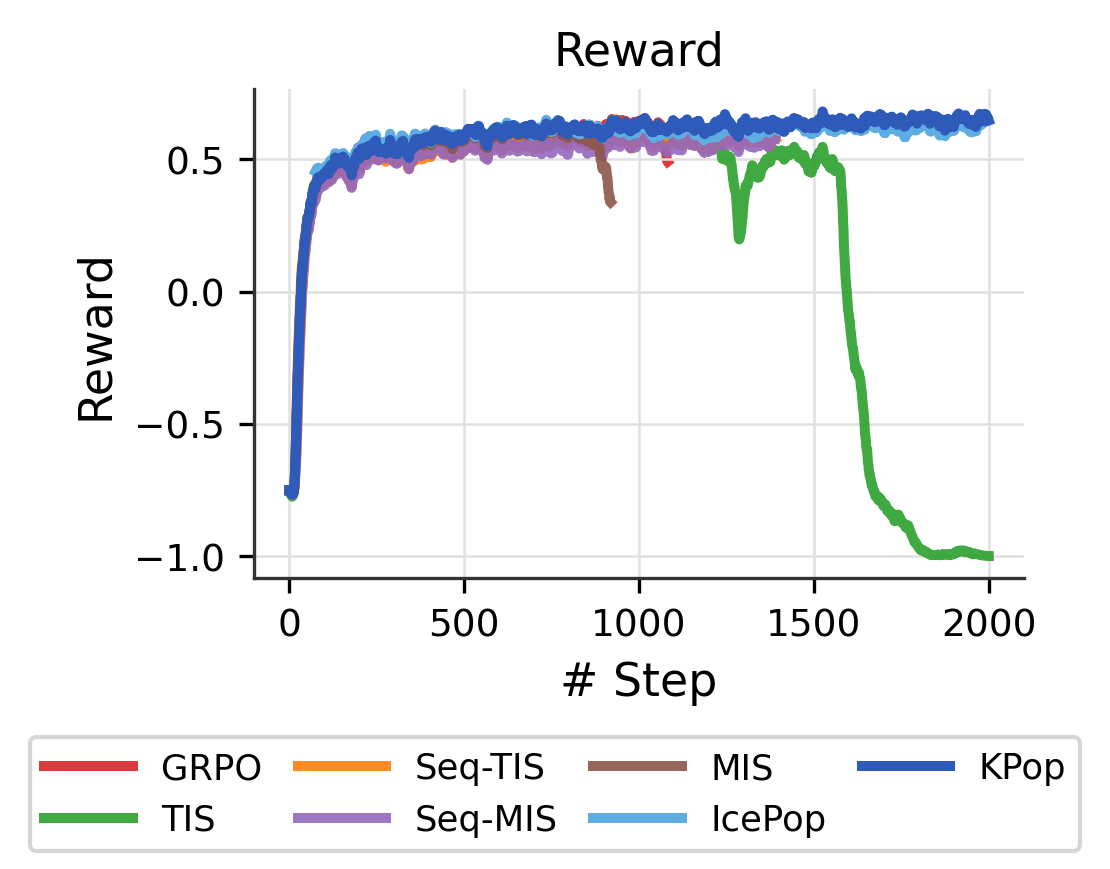}
    \caption{Reward}
  \end{subfigure}%
  \begin{subfigure}{0.33\textwidth}
    \centering
    \includegraphics[width=\linewidth, trim=0 35px 0 0, clip]{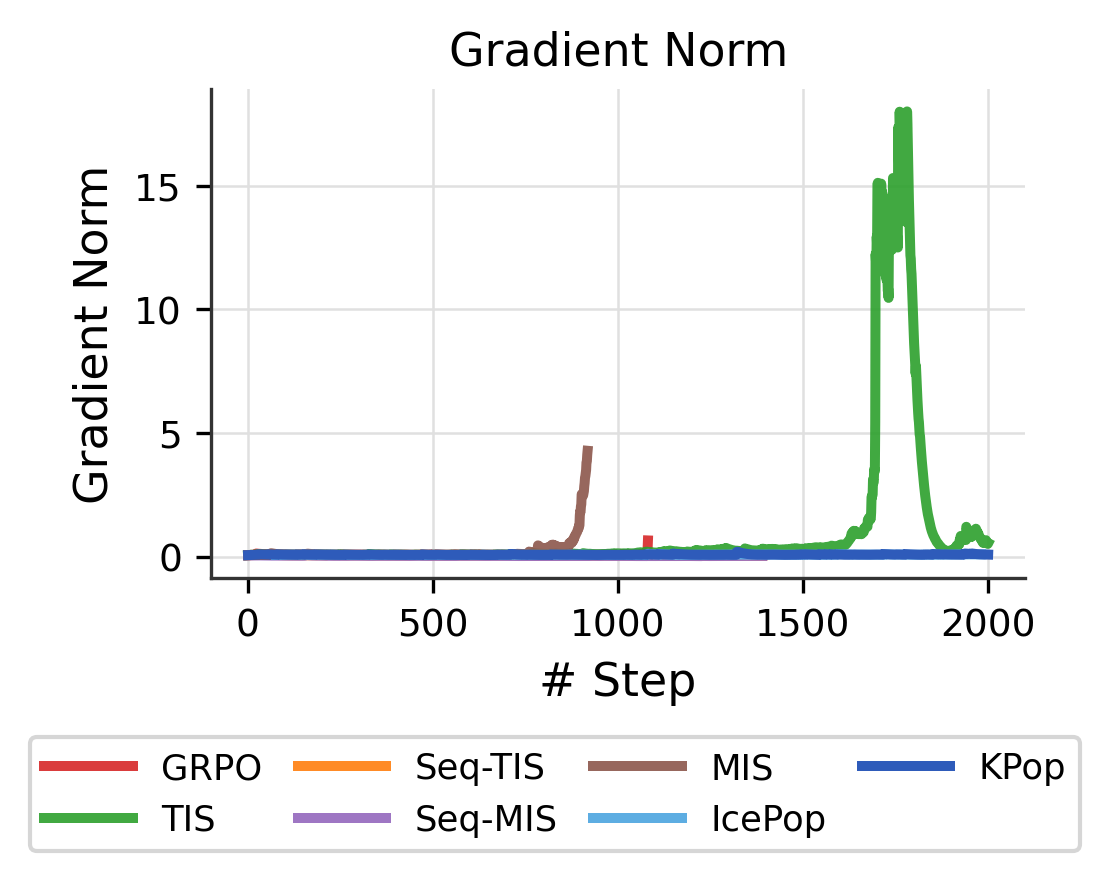}
    \caption{Gradient Norm}
  \end{subfigure}%
  \begin{subfigure}{0.33\textwidth}
    \centering
    \includegraphics[width=\linewidth, trim=0 35px 0 0, clip]{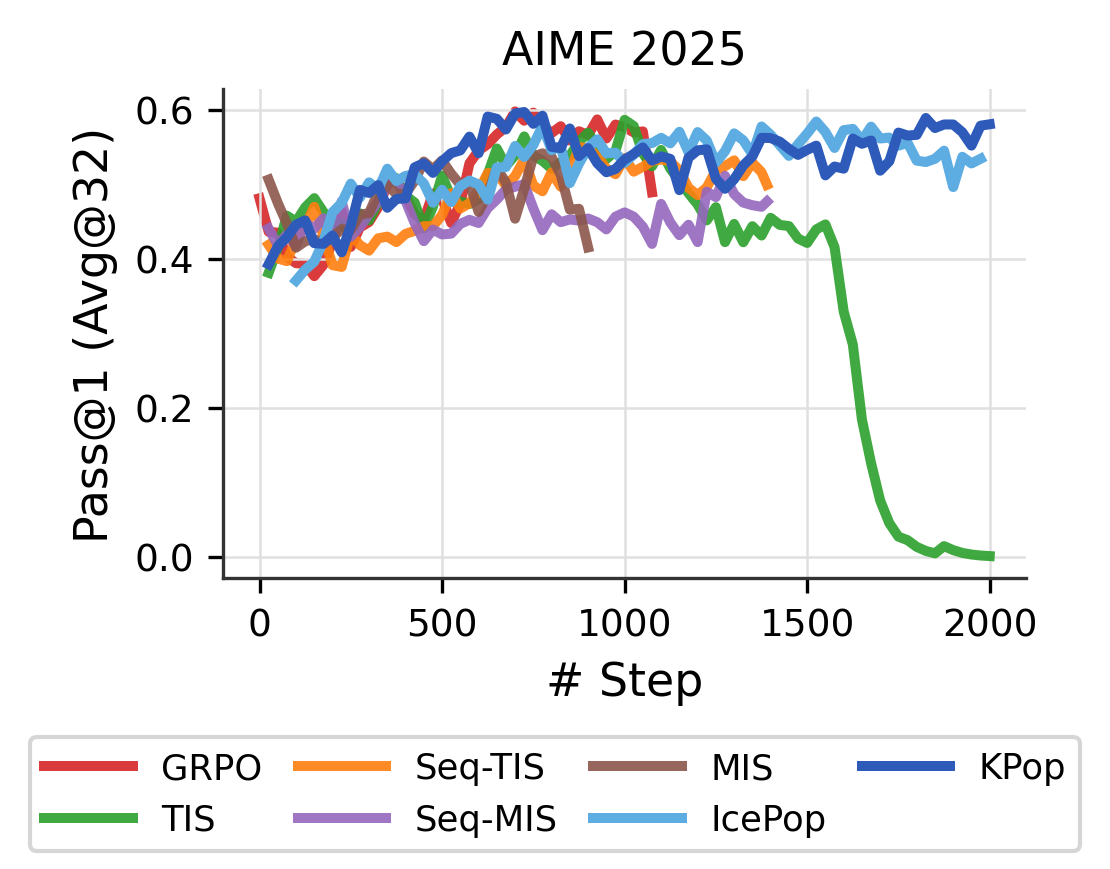}
    \caption{AIME 2025}
  \end{subfigure}
  \vspace{2pt}
  \includegraphics[width=0.35\textwidth, trim=0 0 0 171px, clip]{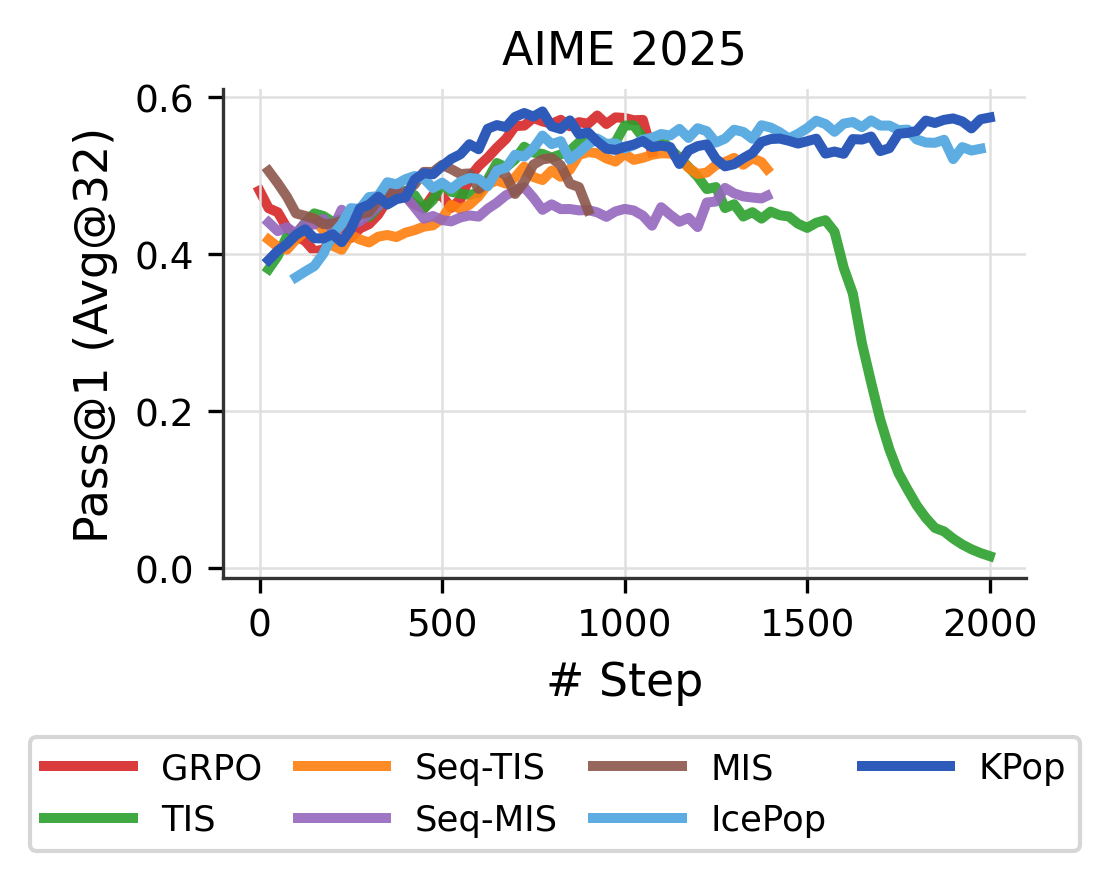}
  \caption{\ours{} vs.\ all baselines on Qwen3-4B-Instruct (dense): reward, gradient norm, and AIME 2025 evaluation.}
  \label{fig:dense_more_baselines_eval}
\end{figure}

\begin{figure}[H]
  \centering
  \includegraphics[width=0.75\textwidth]{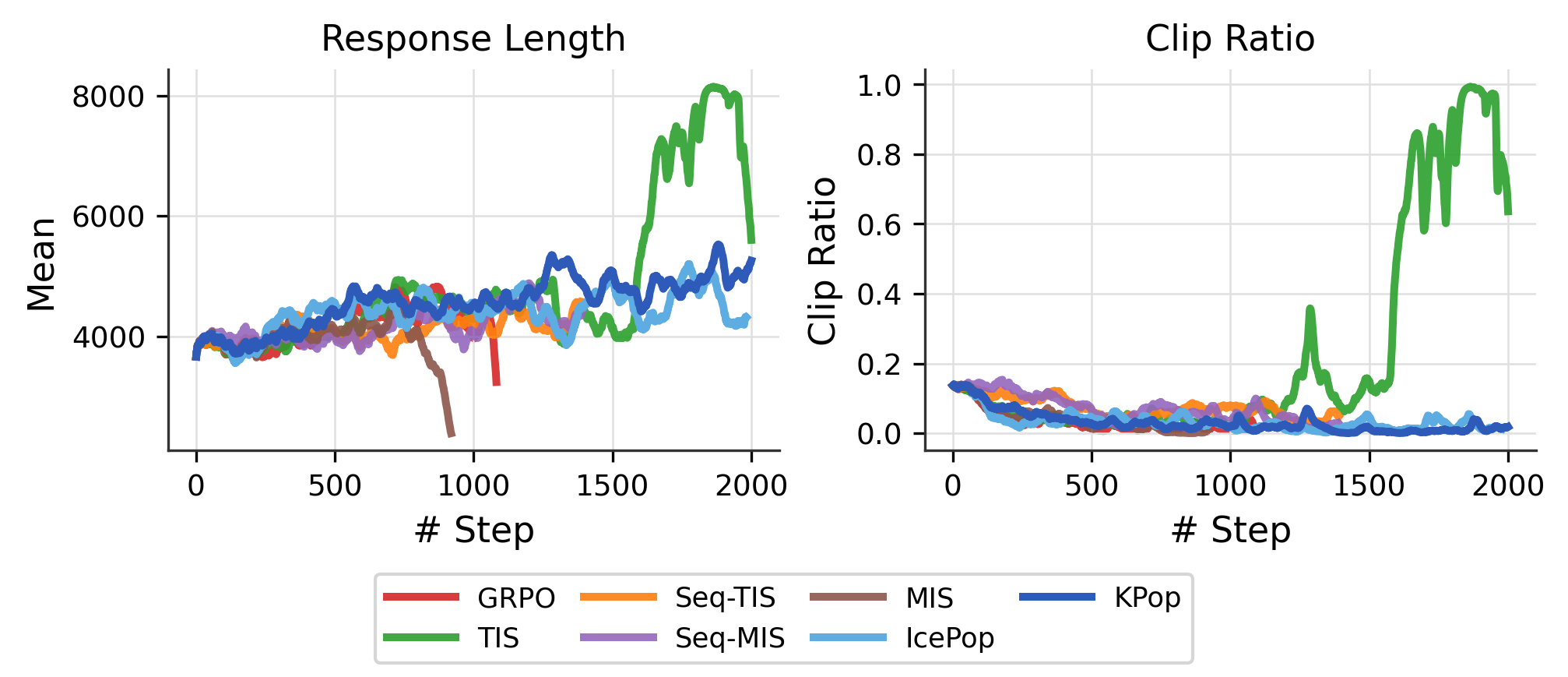}
  \caption{Response length and clip ratio for Qwen3-4B-Instruct.}
  \label{fig:dense_training}
\end{figure}

\begin{figure}[H]
  \centering
\includegraphics[width=0.42\textwidth]{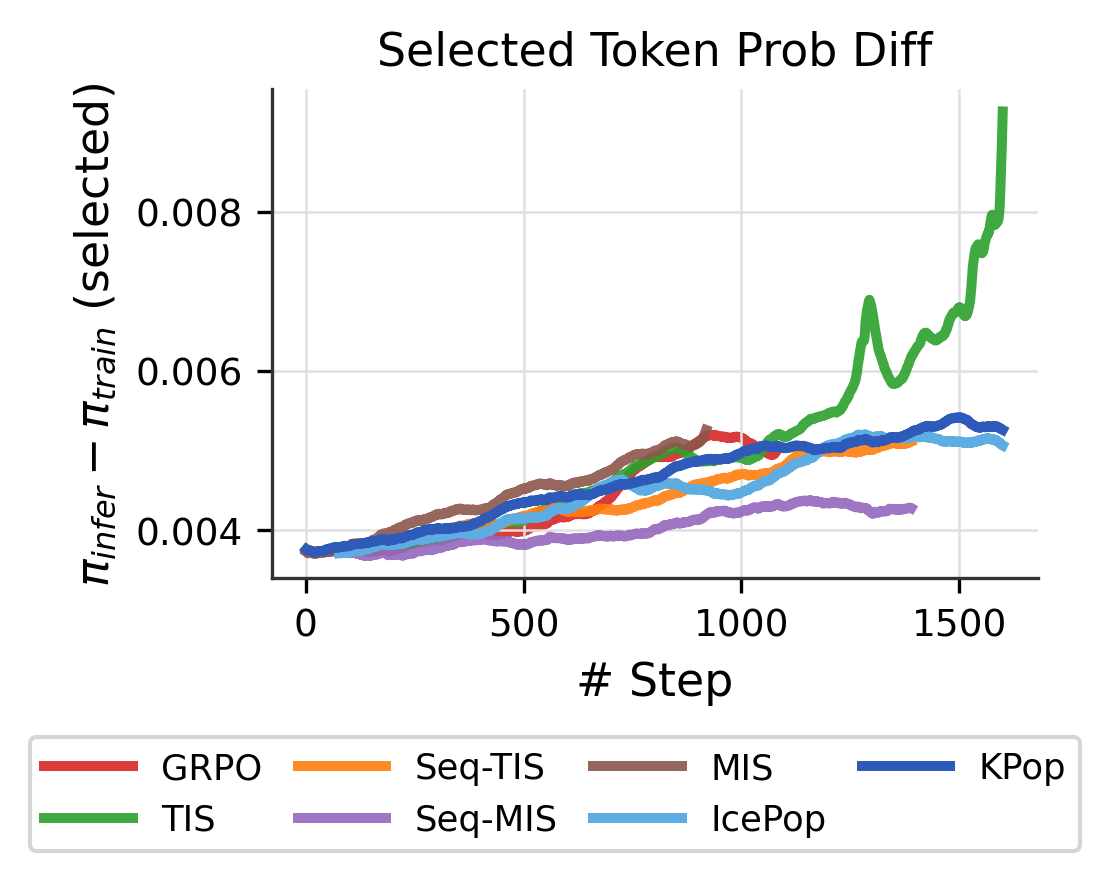}
  \caption{Selected probability difference between training and inference engines for Qwen3-4B-Instruct.}
  \label{fig:dense_training_selected_prob}
\end{figure}

Figure~\ref{fig:dense_more_baselines_eval} compares \ours{} against all baselines on Qwen3-4B-Instruct, showing reward, gradient norm, and AIME 2025 accuracy. \ours{} achieves the highest reward among these methods and maintains stable gradients throughout training, while TIS collapses after step 1500. Figure~\ref{fig:dense_training} shows response length and clip ratio; Figure~\ref{fig:dense_training_selected_prob} confirms that the probability mismatch between engines remains small on this dense model.

\begin{figure}[H]
  \centering
  \begin{subfigure}{0.33\textwidth}
    \centering
    \includegraphics[width=\linewidth]{images/tensorboard_latest/more_baselines_eval_AIME_2025_sm0p6.png}
    \caption{AIME 2025}
  \end{subfigure}%
  \begin{subfigure}{0.33\textwidth}
    \centering
    \includegraphics[width=\linewidth]{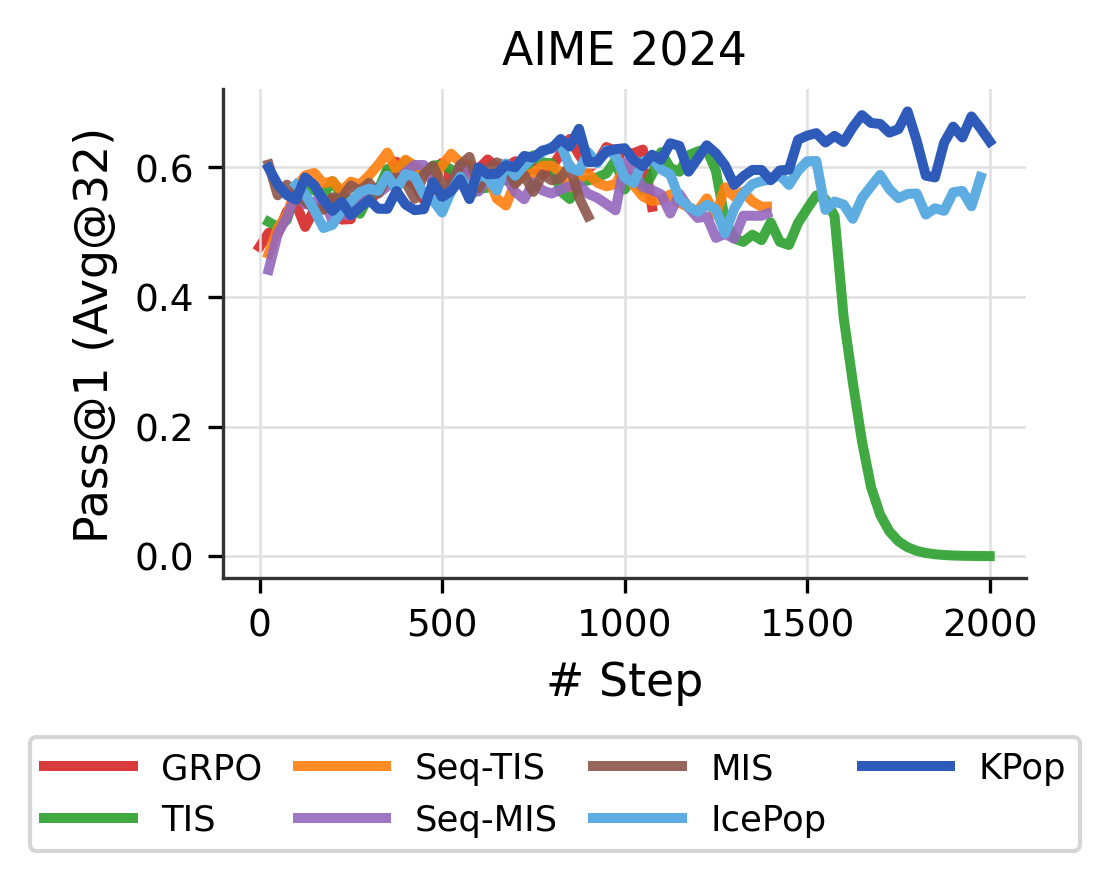}
    \caption{AIME 2024}
  \end{subfigure}%
  \begin{subfigure}{0.33\textwidth}
    \centering
    \includegraphics[width=\linewidth]{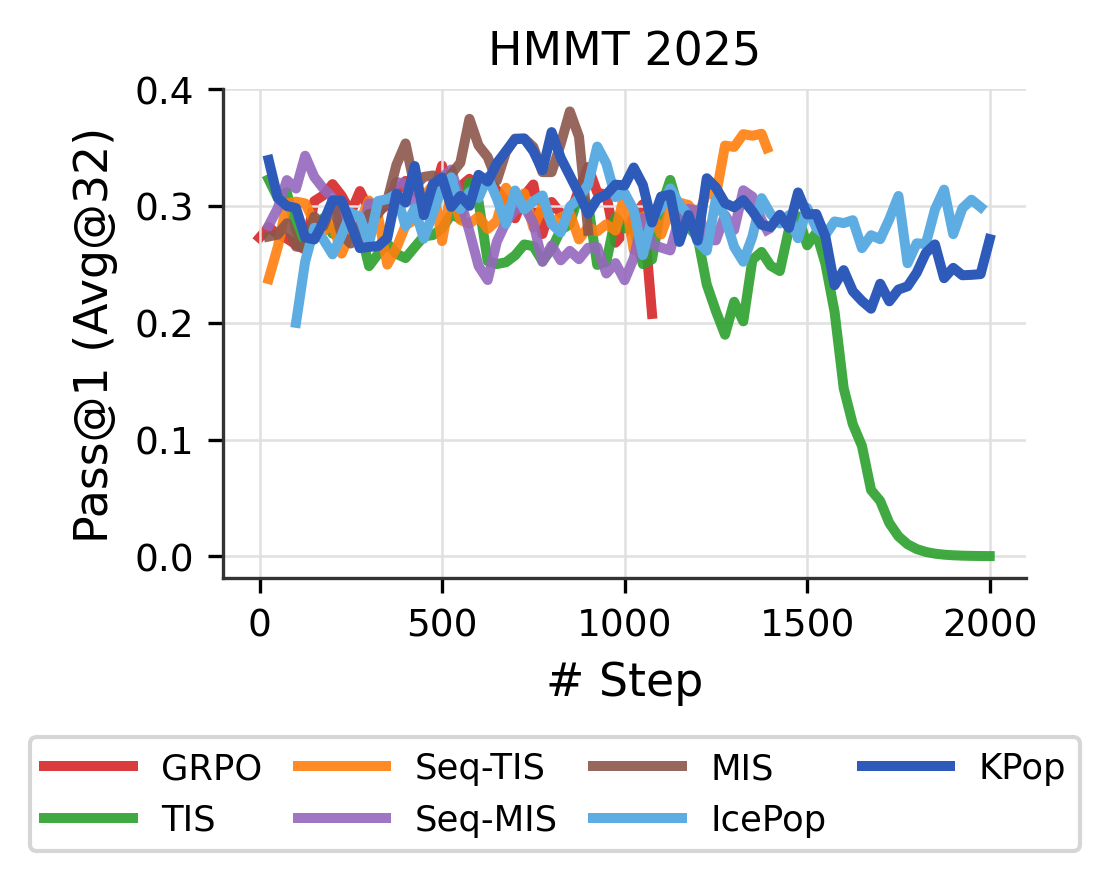}
    \caption{HMMT 2025}
  \end{subfigure}
  \caption{Per-benchmark evaluation with all baselines on Qwen3-4B-Instruct. \ours{} has the best accuracy among these methods on all benchmarks; TIS collapses after step 1500.}
  \label{fig:dense_more_baselines_appendix}
\end{figure}

\subsection{Ablation Training Metrics}
\label{app:ablation_additional}

\begin{figure}[H]
  \centering
  \begin{subfigure}{0.33\textwidth}
    \centering
    \includegraphics[width=\linewidth, trim=70px 38px 70px 0, clip]{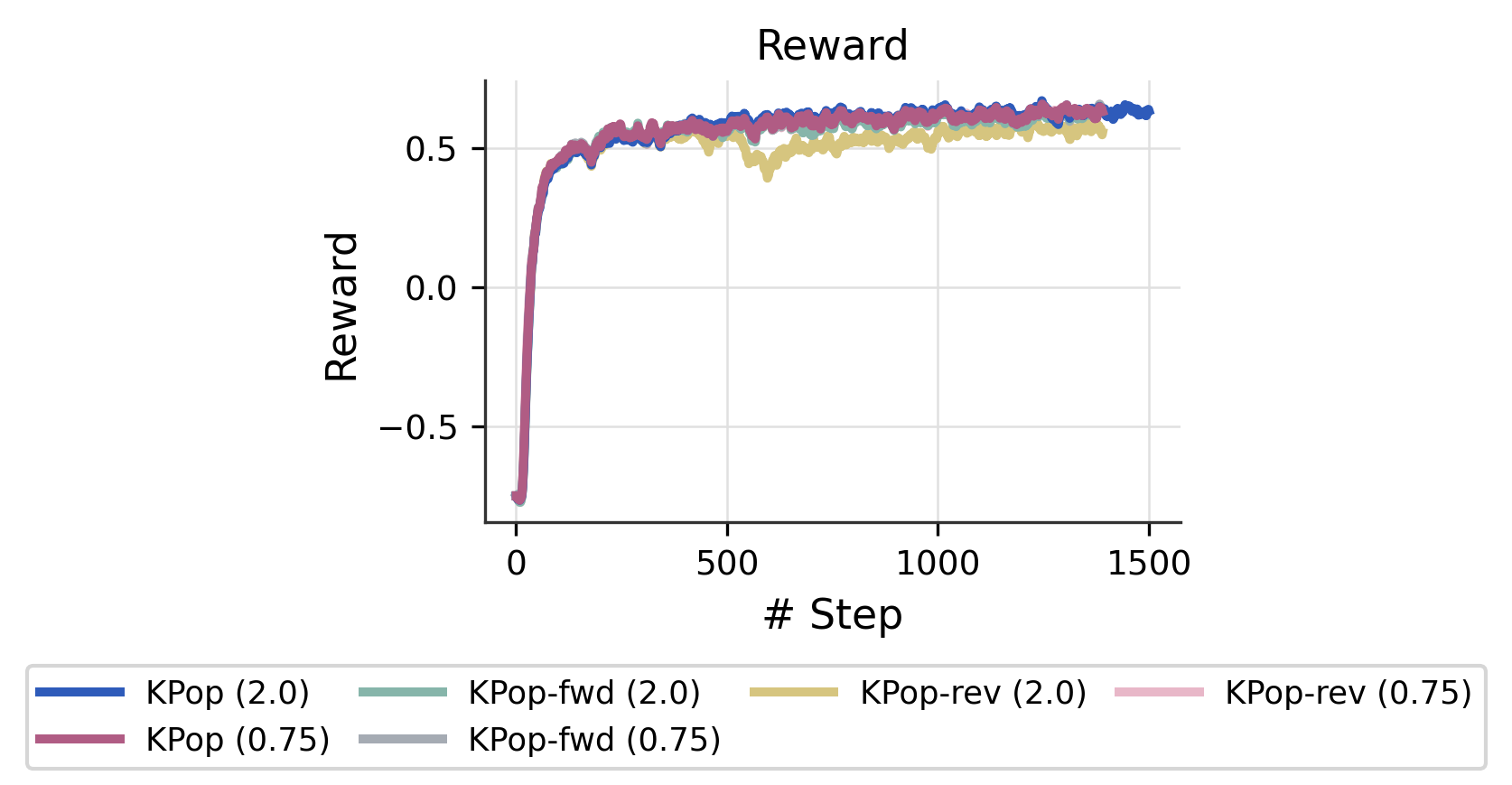}
    \caption{Reward}
  \end{subfigure}%
  \begin{subfigure}{0.33\textwidth}
    \centering
    \includegraphics[width=\linewidth, trim=70px 38px 70px 0, clip]{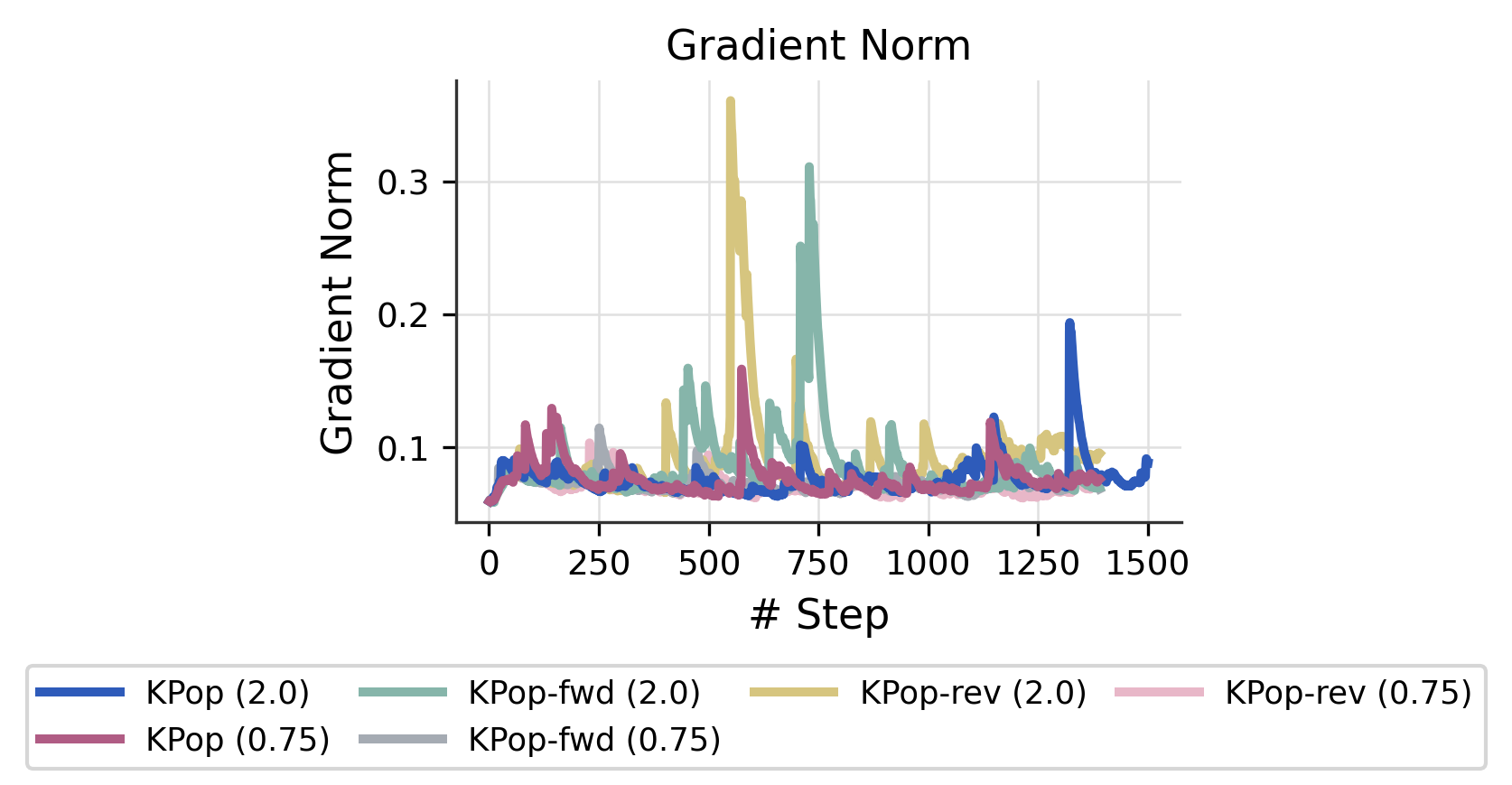}
    \caption{Gradient norm}
    \label{fig:grad_norm_ablation}
  \end{subfigure}%
  \begin{subfigure}{0.33\textwidth}
    \centering
    \includegraphics[width=\linewidth, trim=70px 38px 70px 0, clip]{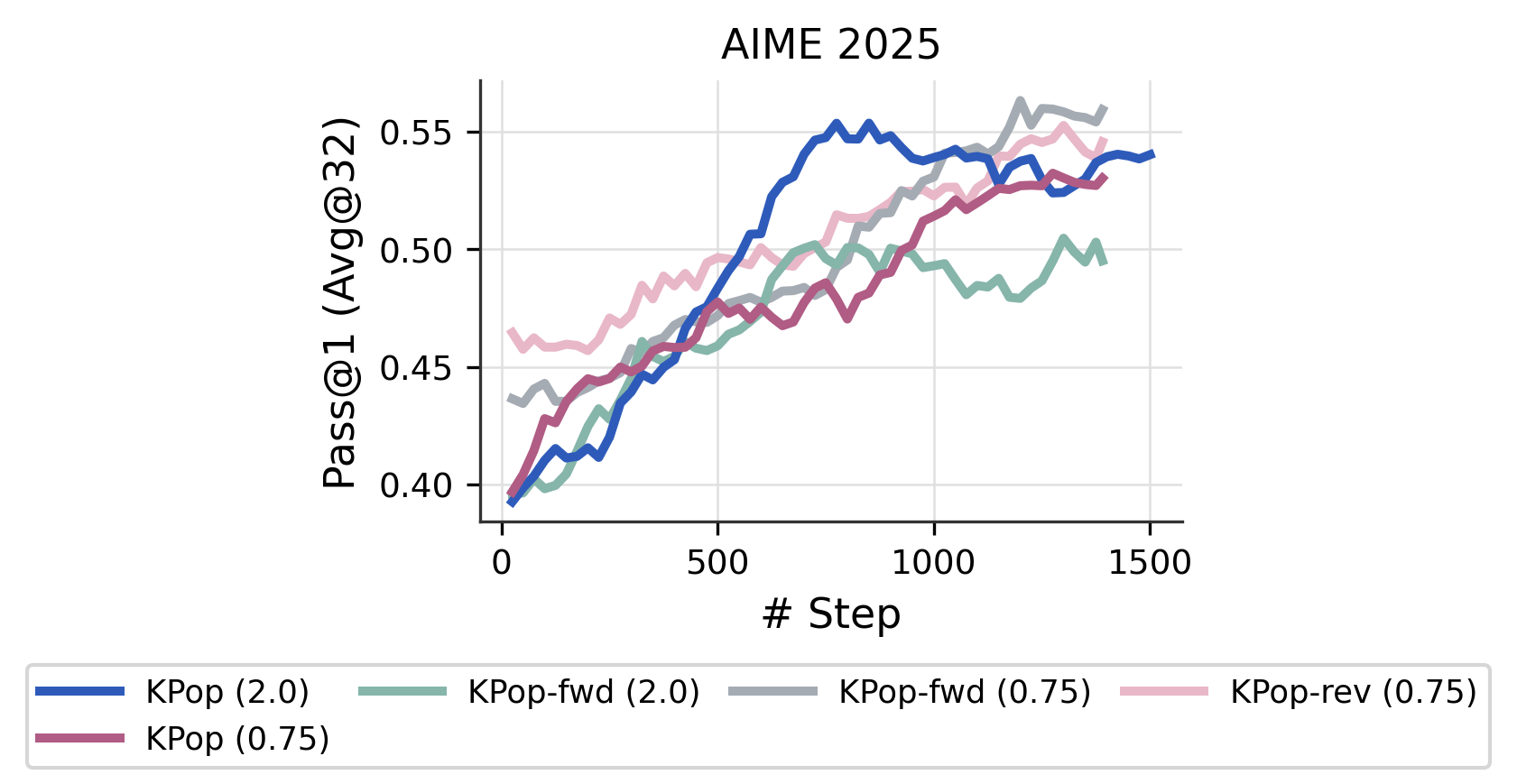}
    \caption{AIME 2025}
  \end{subfigure}
  \vspace{2pt}
  \includegraphics[width=0.55\textwidth, trim=0 0 0 171px, clip]{images/tensorboard_latest/ablation_grad_norm.png}
  \caption{Ablation on Qwen3-4B-Instruct: one-sided vs.\ symmetric \ours, $\delta \in \{0.75, 2.0\}$.}
  \label{fig:ablation}
\end{figure}

\begin{figure}[H]
  \centering
  \includegraphics[width=0.65\textwidth]{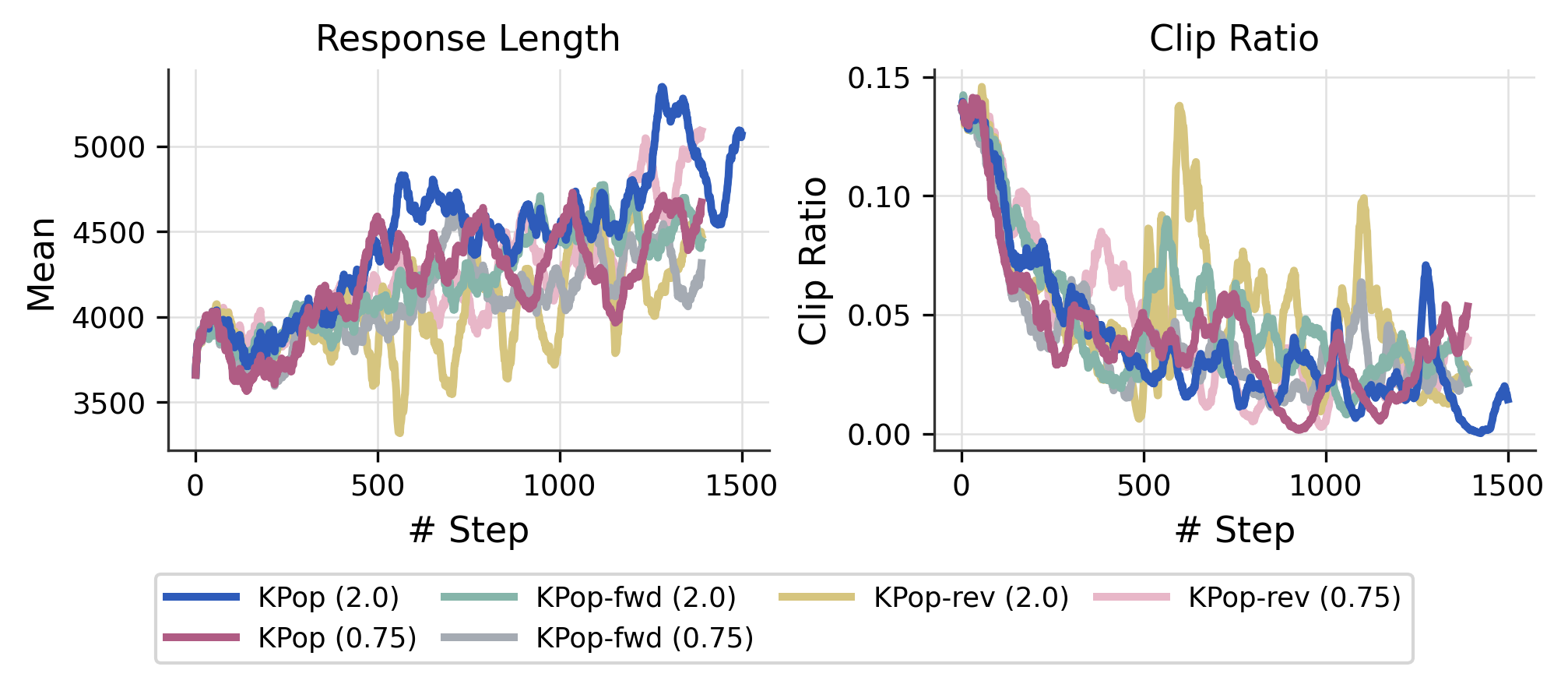}
  \caption{Response length and clip ratio for Qwen3-4B-Instruct (ablation studies).}
  \label{fig:ablation_training_metrics}
\end{figure}

\begin{figure}[H]
  \centering
\includegraphics[width=0.55\textwidth]{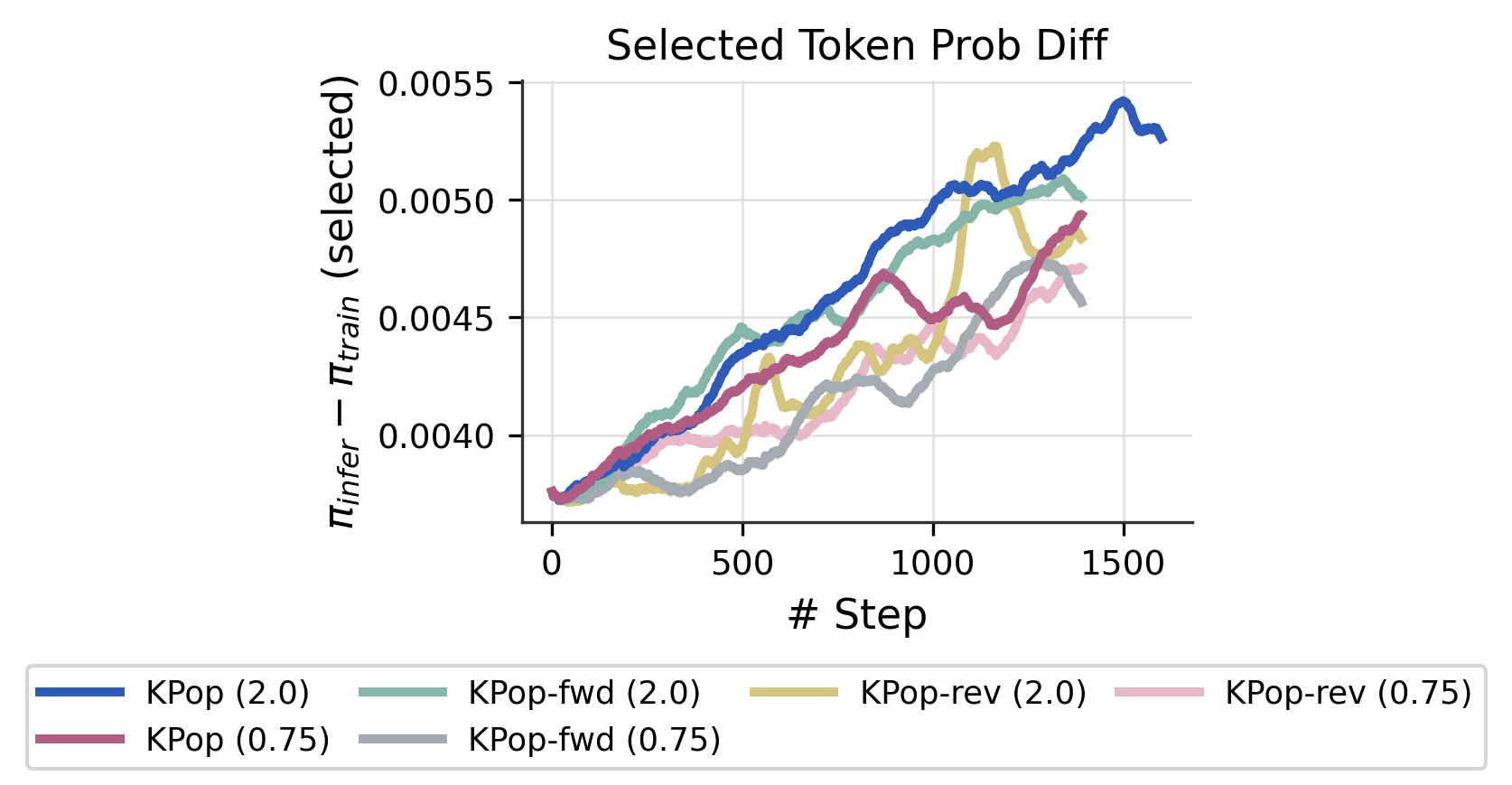}
  \caption{Selected probability difference between training and inference engines for Qwen3-4B-Instruct (ablation studies).}
  \label{fig:ablation_prob_diff}
\end{figure}

\begin{figure}[hbt]
  \centering
  \begin{subfigure}{0.33\textwidth}
    \centering
    \includegraphics[width=\linewidth, trim=70px 38px 70px 0, clip]{images/tensorboard_latest/ablation_eval_AIME_2025_sm0p9.png}
    \caption{AIME 2025}
  \end{subfigure}%
  \begin{subfigure}{0.33\textwidth}
    \centering
    \includegraphics[width=\linewidth, trim=70px 38px 70px 0, clip]{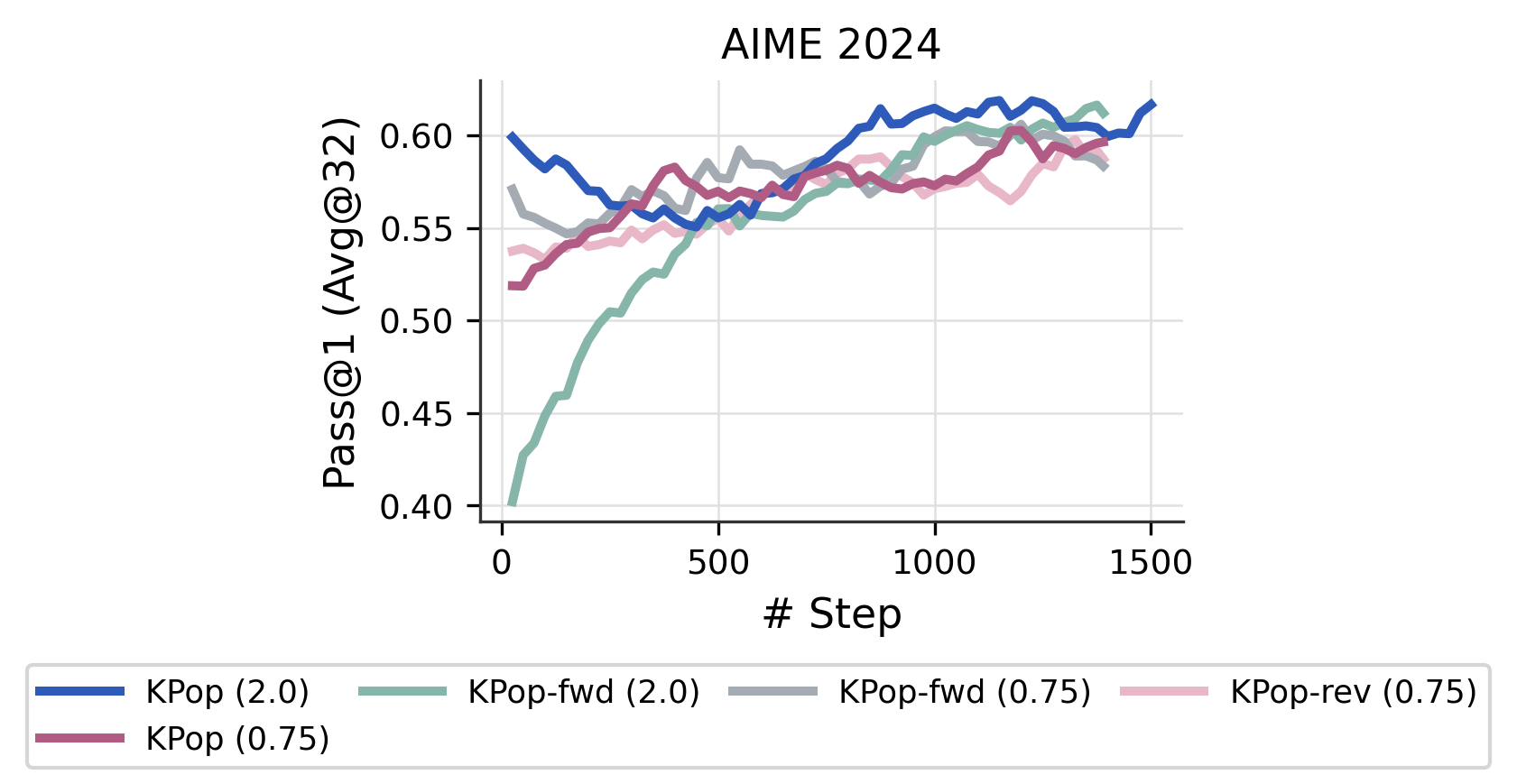}
    \caption{AIME 2024}
  \end{subfigure}%
  \begin{subfigure}{0.33\textwidth}
    \centering
    \includegraphics[width=\linewidth, trim=70px 38px 70px 0, clip]{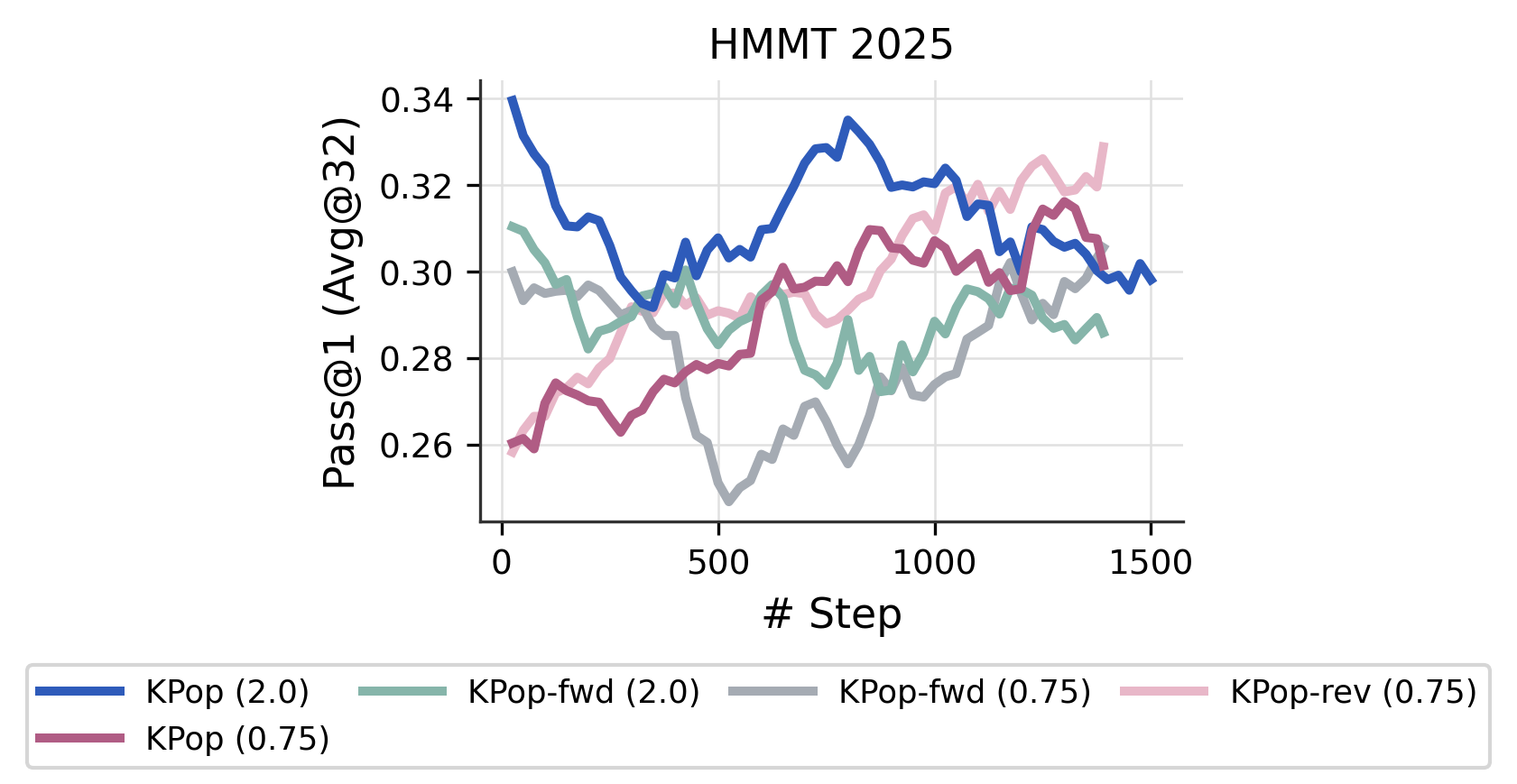}
    \caption{HMMT 2025}
  \end{subfigure}
  \vspace{2pt}
  \includegraphics[width=0.55\textwidth, trim=0 0 0 171px, clip]{images/tensorboard_latest/ablation_eval_AIME_2025_sm0p9.png}
  \caption{Ablation on Qwen3-4B-Instruct. Symmetric \ours{} ($\delta{=}2.0$) vs.\ forward-only and reverse-only variants, and $\delta{=}0.75$.}
  \label{fig:ablation_eval_appendix}
\end{figure}

We provide additional training metrics for the ablation study on Qwen3-4B-Instruct. Figure~\ref{fig:ablation_training_metrics} shows response length and clip ratio across \ours{} variants. Figure~\ref{fig:ablation_prob_diff} shows the probability difference between engines. Figure~\ref{fig:ablation_eval_appendix} provides per-benchmark evaluation curves comparing symmetric \ours{} ($\delta{=}2.0$) with one-sided variants and with $\delta{=}0.75$.

\section{Algorithm and Notation}
\label{app:algorithm}

\begin{algorithm}[h]
\caption{\ours{} policy loss (combined-ratio implementation) (per token $t$)}
\label{alg:kpop}
\begin{algorithmic}[1]
\Require $\log\piold$, $\log\pitheta$, $\log\pimu$, $A_t$,
  $\delta$, $\epsilon_{-}$, $\epsilon_{+}$
\State $r_t \gets \exp(\log\pitheta - \log\pimu)$
\State $d_{\mathrm{fwd}} \gets \KLB{\piold}{\pimu}$;\;
  $d_{\mathrm{rev}} \gets \KLB{\pimu}{\piold}$
\State $m_{\mathrm{disc}} \gets
  \1[d_{\mathrm{fwd}} \leq \delta]\cdot\1[d_{\mathrm{rev}} \leq \delta]$
\State $\ell_t \gets m_{\mathrm{disc}} \cdot
  \min(A_t r_t,\;A_t\,\text{clip}(r_t,1{-}\epsilon_{-},1{+}\epsilon_{+}))$
\end{algorithmic}
\end{algorithm}

\begin{table}[h]
\centering
\caption{Notation summary.}
\renewcommand{\arraystretch}{1.2}
\begin{tabular}{lp{9cm}}
\toprule
\textbf{Symbol} & \textbf{Meaning} \\
\midrule
$q_t = \pimu(y_t)$ & Inference engine probability (behavioral policy) \\
$p_t = \piold(y_t)$ & Training engine probability before gradient update \\
$u_t = \pitheta(y_t)$ & Training engine probability during the gradient update \\
$\piold(y_t)/\pimu(y_t)$ & Discrepancy ratio (system noise) \\
$\pitheta(y_t)/\piold(y_t)$ & Staleness ratio (policy drift) \\
$A_t$ & Sequence-level advantage applied per token ($A_t = \hat{A}_i$ for all $t$ in sequence $i$) \\
$\delta$ & Binary KL threshold for discrepancy masking \\
$\alpha,\beta$ & IcePop ratio bounds \\
$\kappa_\pm$, $c$ & DPPO binary-KL thresholds and ratio cap \\
$\boldsymbol{\xi}$ & Logit perturbation between engines (\S\ref{sec:softmax_absorption}) \\
\bottomrule
\end{tabular}
\end{table}

\end{document}